\documentclass[10pt]{article}
\usepackage{neurips_preprint}

\usepackage{hyperref}
\usepackage{url}
\usepackage{xurl}
\usepackage{graphicx}
\graphicspath{{figures/}}
\usepackage{amsmath}
\usepackage{amssymb}
\usepackage{amsthm}
\usepackage{mathtools}
\usepackage{booktabs}
\usepackage{placeins}
\usepackage{multirow}
\usepackage{makecell}
\usepackage{pifont}
\usepackage{xcolor}
\usepackage[protrusion=true,expansion=true]{microtype}

\newcommand{\cmark}{\ding{51}}
\newcommand{\xmark}{\ding{55}}

\newtheorem{theorem}{Theorem}
\newtheorem{proposition}[theorem]{Proposition}
\newtheorem{lemma}[theorem]{Lemma}

\theoremstyle{definition}
\newtheorem{definition}[theorem]{Definition}
\newtheorem{assumption}{Assumption}
\theoremstyle{remark}
\newtheorem{remark}[theorem]{Remark}

\newcommand{\R}{\mathbb{R}}
\newcommand{\Sp}{\mathbb{S}_{++}}
\newcommand{\Lap}{\mathcal{L}}
\newcommand{\Th}{\Theta}
\newcommand{\one}{\mathbf{1}}
\newcommand{\epq}{\mathbf{e}_{pq}}
\newcommand{\Gscore}{\mathrm{G}}
\newcommand{\dT}{d_{\mathrm{T}}}
\newcommand{\dR}{d}
\newcommand{\Reff}{R_{\sigma}}
\newcommand{\LLMGD}{LLMGD}
\DeclareMathOperator{\Tr}{Tr}

\title{LLMGD: Compressing LLMs with Layerwise Geodesic Distances}

\author{%
  Soumen Sikder Shuvo \qquad Jinwen Wu \qquad Zhuo Feng\\
  Department of Electrical and Computer Engineering\\
  Stevens Institute of Technology\\
  \texttt{\{sshuvo, jwu74, zfeng12\}@stevens.edu}
}

\begin{document}
\maketitle

\begin{abstract}
Compressing large language models (LLMs) requires knowing which layers can
tolerate pruning or reduced precision. We address this with \LLMGD{}, a
layer-sensitivity metric computed from the geometry of the entire calibration
population rather than from a statistic of a layer's weights, activations or
gradients. A graph is built over all calibration samples at a layer's input and
again at its output, each graph is turned into a symmetric positive definite
(SPD) precision matrix through a probabilistic graphical model, and the score is
the affine-invariant Riemannian distance between the two matrices. We
characterize exactly what this distance measures. Writing $\lambda_i$ for the
generalized eigenvalues of the two precision matrices, \LLMGD{} is the $\ell_2$
norm of $(\log\lambda_1,\dots,\log\lambda_N)$, and the $\ell_\infty$ norm of the
same vector is the Thompson metric, which equals the log distortion of the two
quadratic forms and upper bounds twice the log of the layer's node-restricted
bi-Lipschitz constant. The two norms agree up to a factor of $\sqrt{N}$, and we
give a statistical reason to prefer the $\ell_2$ member. Applied to a layer's
clean and quantized representations, the same identity bounds the geometric
damage that quantization causes. Empirically, we study mixed-precision
quantization and layer pruning. Against nine layer-sensitivity criteria on 24
models from ten families (1.3B to 32B parameters), including Hessian-trace,
Fisher, gradient-based and quantization-aware criteria, \LLMGD{} matches the
strongest of them in the number of high-precision layers needed at both the
$1.10\times$ and $1.05\times$ perplexity targets, using only forward passes
through the unquantized model. It also clearly outperforms cosine similarity, the
most widely used criterion computed from hidden states: it needs fewer
high-precision layers on most models and gives a $1.34\times$ weight-memory
reduction at the $1.05\times$ target, against $1.26\times$. For
pruning, blockwise \LLMGD{} selects contiguous blocks whose replacement yields
post-pruning perplexity up to $8\times$ lower than cosine-similarity selection
and up to $17\times$ lower than KL-divergence selection on OPT models. On
mathematical reasoning, keeping four \LLMGD{}-selected layers in FP16 recovers
most of the math-benchmark accuracy lost to INT4.
\end{abstract}

\section{Introduction}

Large language models are expensive to deploy in memory, latency and energy
\citep{vaswani2017attention, touvron2023llama, zhang2022opt}, and model
compression is the standard response. Its two most common forms, pruning, which
removes transformations, and quantization, which lowers their numerical
precision, operate at different levels but rest on one question: which
transformations in a transformer matter, and which can be simplified without
hurting model quality.

There is growing evidence that layers are far from equally important. Some carry
out substantial representational updates, while others barely change the
residual stream or tolerate coarse numerical approximation
\citep{geva2020transformer, Voita2019TheBE, men2024shortgpt,
gromov2024unreasonable}. A principled way to measure the role of each layer is
therefore needed.

We take a geometric view. A transformer layer maps an input hidden-state manifold
to an output hidden-state manifold, and how strongly it distorts that manifold is
a natural indicator of its role. A contiguous block that changes the geometry
only slightly is a candidate for removal, and a single layer that distorts it
strongly is likely to be sensitive to reduced precision; both are granularities
of the same quantity.

We make this precise with \textbf{\LLMGD{}}, a layerwise criterion based
on geodesic distances between precision matrices estimated from hidden states. We
use probabilistic graphical models to derive precision matrices summarizing the
dependency structure of a layer's embeddings. These matrices are symmetric
positive definite (SPD) and so lie on a non-Euclidean manifold where distances
are measured by the affine-invariant Riemannian metric (AIRM), giving a smooth
measure of representational distortion at two granularities:
blockwise over contiguous intervals for pruning, and layerwise for
mixed-precision allocation. The criteria in common use score a layer from its own
weights, its activation statistics, gradients, or the loss of a quantized model.
\LLMGD{} instead scores it by how it deforms the relational geometry of the whole
calibration population, through a graph over samples rather than a statistic of
features.

\LLMGD{} also admits an exact geometric interpretation: it is the $\ell_2$ norm
of the log generalized eigenvalues of the precision matrices at a layer's input
and output, whose $\ell_\infty$ norm is the Thompson metric
\citep{thompson1963certain, bhatia2007positive}, the exact log distortion of the
two quadratic forms. It requires only forward passes through the unquantized
model, with no gradients, second-order information or quantized network, and the
comparison against criteria that need these is the main empirical content of the
paper. We claim effectiveness relative to the nine alternatives we implement, on
the models and settings we describe, not optimality or dominance on every model;
Section~\ref{sec:quant} reports where competing criteria do better and
Section~\ref{sec:limits} what we have not tested.

\paragraph{Contributions.}
\begin{itemize}
\item We propose scoring layer sensitivity by the deformation a layer applies to
the geometry of the whole calibration population, and instantiate it as
\LLMGD{}, a geodesic distance between SPD precision matrices of sample graphs,
used blockwise for pruning and layerwise for quantization
(Section~\ref{sec:method}).
\item We compare \LLMGD{} against nine layer-sensitivity criteria on 24 models from
ten families, organized by what each criterion requires at computation time.
Needing neither gradients nor a quantized model, \LLMGD{} matches the strongest
criteria, which need one or both, and clearly outperforms cosine similarity; we
report where it wins, ties and loses (Section~\ref{sec:quant}).
\item We characterize \LLMGD{} geometrically. It is the $\ell_2$ norm of a
log-spectrum whose $\ell_\infty$ norm is the Thompson metric, which equals the
log distortion of the layer's quadratic forms exactly and bounds its
node-restricted bi-Lipschitz distortion in the induced resistance metrics; the
two norms are equivalent up to $\sqrt{N-1}$ for the precision matrices we
construct. Applied to a layer's clean and quantized precision matrices, the same
identity bounds the damage quantization does to that layer's representation
(Section~\ref{sec:theory}).
\end{itemize}

\section{Related Work}

\paragraph{Probabilistic graphical models.} PGMs model dependencies among random
variables through graph-based representations \citep{koller2009probabilistic}. In
the setting we use, each node is a sample embedding and weighted edges connect
samples with strong pairwise affinity, so the edge configuration collectively
approximates the underlying data manifold \citep{rubin2020manifold}. Our precision
matrices are estimated by graph learning from smooth signals
\citep{dong2016learning, kalofolias2016learn, dong2019learning}, a
Laplacian-constrained specialization of graphical Lasso \citep{friedman2008sparse},
and sparsified using spectral sparsification \citep{spielman2011spectral}
implemented through low-resistance-diameter decomposition
\citep{cheng2024sagman, aghdaei2022hyperef}.

\paragraph{Layer pruning.} Depth pruning removes whole layers or blocks rather
than attention heads \citep{michel2019sixteen}, filters
\citep{mccarley2019structured}, or individual weights
\citep{frantar2023sparsegpt, sun2024simple, xia2024sheared}. ShortGPT
\citep{men2024shortgpt} ranks layers by Block Influence, LaCo \citep{yang2024laco}
merges layers, \citet{gromov2024unreasonable} use angular distance between
residual states, and \citet{kim2024shortened} and \citet{song2024} study depth
pruning with and without recovery training. Block Influence equals
$1 - \text{cosine similarity}$ and so shares the limitations of angular criteria
discussed in Appendix~\ref{app:baselines}. Unlike methods that remove layers without
adaptation, we replace the removed block with a lightweight trained module, which
also preserves the sequential computation flow more naturally than pruning
non-contiguous layers.

\paragraph{Layer sensitivity for quantization.} A large family of criteria rank layers by estimated sensitivity so that precision
can be allocated unevenly: HAWQ \citep{dong2019hawq} uses the top Hessian eigenvalue and HAWQ-V2
\citep{dong2020hawqv2} the Hessian trace, optionally weighted by the quantization
perturbation of the weights; SqueezeLLM \citep{kim2024squeezellm} uses Fisher information;
SensiBoost and KurtBoost \citep{huang2025sensiboost} use, respectively, the output
error a layer incurs when its weights are quantized and the kurtosis of its weights;
DeltaLoss \citep{cheng2025signroundv2} estimates the loss change under
quantization by a first-order expansion, combining quantization error with
gradients taken on the quantized model; and NVIDIA AutoQuantize \citep{nvidia2024modelopt} scores candidate
formats using gradient information. These criteria differ not only in accuracy but in what they
require at computation time, and Section~\ref{sec:quant} organizes them on that
basis. Uniform low-bit methods such as GPTQ \citep{frantar2023gptq}, AWQ
\citep{lin2024awq} and HQQ \citep{badri2023hqq} are complementary; we use HQQ as
the quantizer and compare allocation criteria on top of it.

\paragraph{Geometry of SPD matrices.} The affine-invariant metric on the SPD cone \citep{pennec2006riemannian,
bhatia2007positive} is one of several natural choices,
alongside the log-Euclidean metric \citep{arsigny2007geometric} and the Thompson
(part) metric \citep{thompson1963certain, bhatia2007positive}.
Section~\ref{sec:theory} shows that the last of these is precisely the quantity a
bi-Lipschitz analysis calls for, and explains why we nonetheless compute the
affine-invariant one. Methods that compare representations by similarity indices such as CKA
\citep{kornblith2019similarity} are invariant to isotropic scaling, so a layer
that changes the scale of its representation is indistinguishable from one that
leaves it unchanged; cosine similarity, which we use as a baseline, has the same
property. \LLMGD{} does register a change of scale. This lets it see a
rescaling that these measures miss, but it also means the score mixes changes of
scale with changes of geometry, which Section~\ref{sec:limits} discusses as a
possible confound. Like these measures it is symmetric, and so does not separate
expansion from contraction.

\section{Layerwise Geodesic Distance}
\label{sec:method}

\begin{figure}[t]
    \centering
    \includegraphics[width=\linewidth]{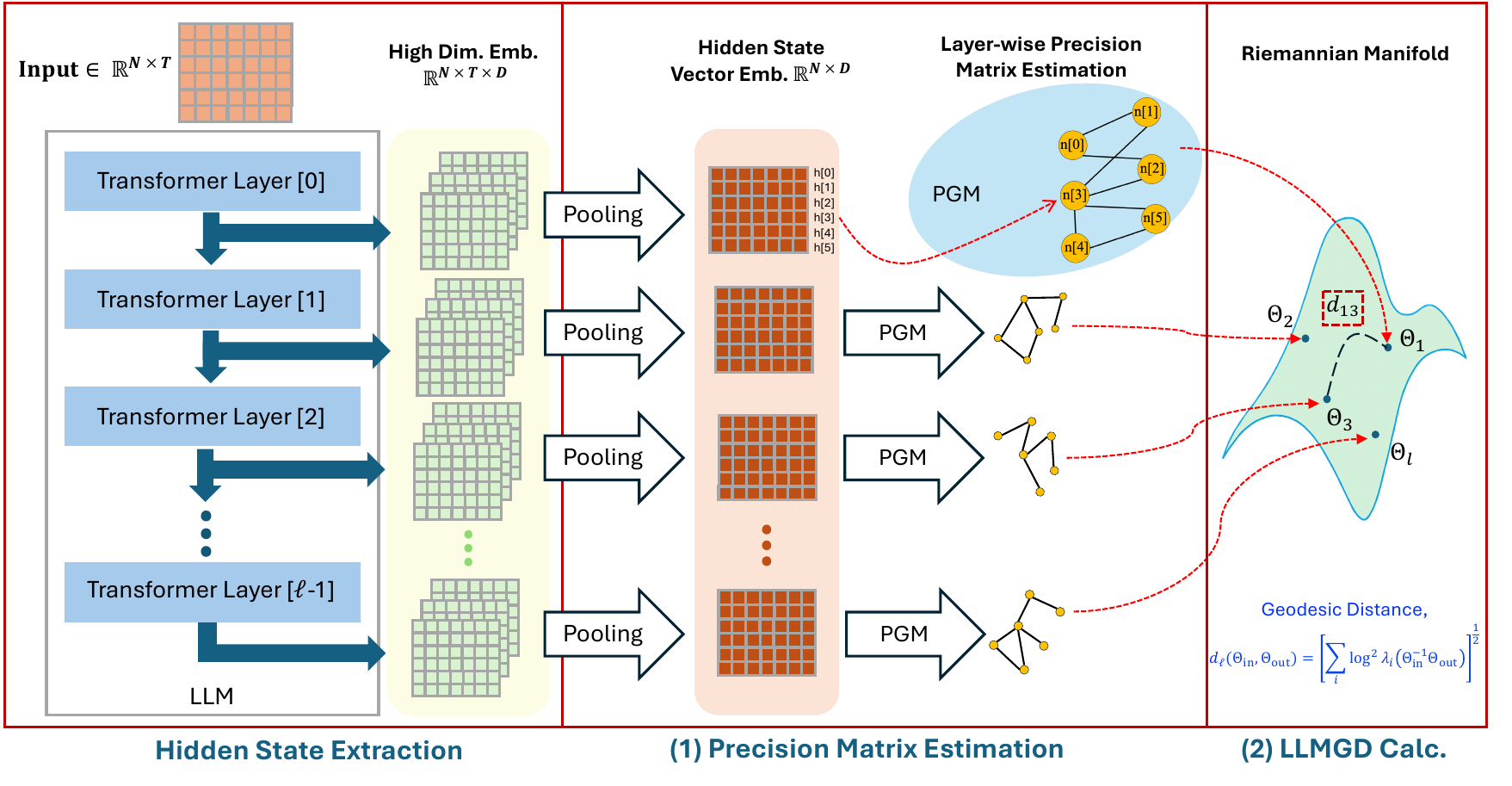}
    \caption{A high-level overview of the \LLMGD{} pipeline, including hidden
    state extraction, (Phase 1) construction of a graph-based precision matrix
    motivated by a PGM, and
    (Phase 2) geodesic distance computation between precision matrices using the
    Riemannian metric. The distance is computed once, from the unquantized model,
    using forward passes only.}
    \label{fig:overview}
\end{figure}

Figure~\ref{fig:overview} outlines the \LLMGD{} pipeline, which consists of two
phases: (1) precision matrix construction from hidden-state embeddings, and (2)
geodesic distance computation on the SPD manifold.

\subsection{Precision Matrix Construction}
\label{sec:phase1}

\paragraph{Hidden state extraction and pooling.} We sample $N$ sequences from a
calibration corpus, pass them through the model in evaluation mode, retrieve the
full stack of hidden states, and mean-pool over the token dimension to obtain one
vector per sequence per layer:
\begin{equation}
\mathbf{h}_p^{(\ell)} \;=\; \frac{1}{T_p}\sum_{t=1}^{T_p}\mathbf{H}^{(\ell)}_{p,t}
\;\in\;\R^{D},
\qquad p = 1,\dots,N ,
\end{equation}
where $\mathbf{H}^{(\ell)}_{p,t}\in\R^D$ is the embedding of token $t$ of sample
$p$ at layer $\ell$ and $D$ is the hidden width. Stacking over samples gives
$X^{(\ell)}\in\R^{N\times D}$. The orientation of $X^{(\ell)}$ is the modeling
choice on which the rest of the construction depends, so we state it explicitly:
we treat the $N$
samples as graph nodes and the $D$ coordinates as $D$ real-valued signals on
those nodes. This is the graph-learning-from-smooth-signals setting of
\citet{dong2016learning} and \citet{kalofolias2016learn} rather than a Gaussian
graphical model over feature dimensions, so the object we estimate is $N \times N$
and describes the geometry of the sample cloud, which is what a layer map acts
on.

\paragraph{Precision matrix construction.} Under a Gaussian Markov random field
with precision $\Th\in\Sp^{N}$, the log-likelihood of the observed signals is, up
to constants, $\log\det\Th - \tfrac{1}{D}\Tr(X^\top \Th X)$. Restricting $\Th$ to
the Laplacian-plus-identity family gives
\begin{equation}
\label{eq:gsp}
\max_{\Th}\; F(\Th) \;=\; \log\det\Th \;-\; \frac{1}{D}\,\Tr\!\left(X^{\top}\Th X\right),
\qquad \text{s.t.}\quad
\Th = \Lap + \tfrac{1}{\sigma^{2}} I_N ,\;\; \Lap\in\mathfrak{L},
\end{equation}
where $\mathfrak{L}$ is the set of valid combinatorial Laplacians of weighted
undirected graphs on $N$ nodes, meaning non-positive off-diagonal entries and
zero row sums, and $\sigma^2>0$ is a prior variance on the features. Writing
$x_p$ for the $p$-th row of $X$,
\begin{equation}
\Tr(X^\top \Lap X) \;=\; \sum_{(p,q)\in E} w_{pq}\,\|x_p - x_q\|_2^{2},
\end{equation}
so the second term of \eqref{eq:gsp} is a smoothness penalty while the
log-determinant rewards spectral spread; the two correspond to $\log\det(\Th)$ and
$\Tr\langle\Th S\rangle$ in graphical Lasso \citep{friedman2008sparse}. Since
$\Lap\one = 0$, every feasible $\Th$ satisfies $\Th\one = \sigma^{-2}\one$ and
$\Th \succ 0$ for finite $\sigma^2$, which places $\Th$ on the SPD cone. All
off-diagonal entries are non-positive, so the estimate is an attractive GMRF
\citep{dong2019learning, slawski2015estimation}.

\begin{remark}[On the $\ell_1$ term]
Laplacian-constrained formulations are often written with an additional
$\beta\|\Th\|_1$ penalty inherited from graphical Lasso. On the feasible set of \eqref{eq:gsp} that term evaluates to
$4\sum_{(p,q)\in E} w_{pq} + N/\sigma^2 = 2\Tr(\Lap) + N/\sigma^2$, so it acts as a
uniform shrinkage of total edge weight rather than as a differential penalty on
individual edges. \citet{ying2020does} show that under Laplacian constraints an
$\ell_1$ term does not promote sparsity and can produce denser graphs. We
therefore omit it and obtain sparsity from the explicit sparsification step
below.
\end{remark}

\paragraph{Graph construction and sparsification.} We do not solve \eqref{eq:gsp} to optimality. We construct a Laplacian-plus-identity
surrogate that \eqref{eq:gsp} motivates, in two steps. We first build a
$k$-nearest-neighbor graph on $\{x_p\}$ using Euclidean distance, with weights
$w_{pq}=\|x_p-x_q\|_2^{-2}$, and symmetrize it. A Gaussian alternative,
$w_{pq}=\exp(-\|x_p-x_q\|_2^2/\tau)$ with $\tau$ the median squared distance over all
$k$-NN pairs, gives almost the same results: averaged over the 23 models of
Section~\ref{sec:quant} it needs 13.52 and 21.26 FP16 layers at the two targets,
against 13.65 and 21.09. The analysis of Section~\ref{sec:theory} holds for any
nonnegative weights; only the derivation of the edge score in
Appendix~\ref{app:edge} assumes the inverse-square form. We then prune edges in increasing order of the importance score
\begin{equation}
\label{eq:rho}
\rho_{pq} \;=\; w_{pq}\,\Reff(p,q),
\qquad
\Reff(p,q) \;=\; \epq^{\top}\Th^{-1}\epq ,
\quad \epq = \mathbf{e}_p - \mathbf{e}_q ,
\end{equation}
which derives from the first-order stationarity condition of \eqref{eq:gsp} in
$w_{pq}$ (Appendix~\ref{app:edge}) and is the regularized analogue of the edge
sampling probability used in spectral sparsification
\citep{spielman2011graph}. We implement this with
low-resistance-diameter decomposition \citep{cheng2024sagman, aghdaei2022hyperef}.
Note that $\Reff$ is the \emph{regularized} effective resistance, defined through
$\Th^{-1}$ rather than through the pseudoinverse $\Lap^{\dagger}$. It is finite whether or not the graph is connected, which removes both the
connectivity requirement and the pseudoinverse approximation that an unregularized
resistance would introduce.

\subsection{Geodesic Distance on the SPD Cone}

\begin{definition}[\LLMGD{}]
\label{def:llmgd}
For $\Th_X,\Th_Y\in\Sp^{N}$, let $\lambda_1,\dots,\lambda_N > 0$ be the
generalized eigenvalues of the matrix pencil $(\Th_Y,\Th_X)$, that is the
eigenvalues of $\Th_X^{-1}\Th_Y$, and let
$v = (\log\lambda_1,\dots,\log\lambda_N)$. Then
\begin{equation}
\label{eq:llmgd}
\Gscore(\Th_X,\Th_Y) \;=\; \|v\|_2 \;=\;
\left[\sum_{i=1}^{N}\log^{2}\lambda_i\right]^{1/2}.
\end{equation}
\end{definition}

This is the affine-invariant Riemannian distance
$\|\log(\Th_X^{-1/2}\Th_Y\Th_X^{-1/2})\|_F$ \citep{pennec2006riemannian}, a matrix
analogue of
$|\log(a/b)|$ for positive scalars \citep{bonnabel2010riemannian}. Its
invariance is under congruence, $\Th\mapsto A\Th A^\top$ for invertible
$A\in\R^{N\times N}$, which acts on the $N$-dimensional sample space rather than
on the hidden space. With respect to the hidden states themselves, the
construction is invariant only to rotations, reflections and translations, since
it depends on them only through pairwise Euclidean distances. We use the
distance at two granularities:
\begin{align}
\text{layerwise:}\quad & \Gscore_{\ell} \;=\; \Gscore\!\left(\Th^{(\ell-1)},\,\Th^{(\ell)}\right), \\
\text{blockwise:}\quad & \Gscore_{[a:b]} \;=\; \Gscore\!\left(\Th^{(a-1)},\,\Th^{(b)}\right).
\end{align}
$\Gscore_\ell$ measures how much a single layer deforms the sample geometry and
drives mixed-precision allocation; $\Gscore_{[a:b]}$ measures the cumulative
deformation of a contiguous block and drives pruning. Smaller values indicate
lower distortion, meaning the transformation better preserves the geometric
structure of the data. Since $\|v\|_2$ grows with $N$, comparisons across
calibration sizes should use $\widehat{\Gscore} = \Gscore/\sqrt{N}$; rankings
within a model are unaffected.

\paragraph{Using the score.} For pruning we select the contiguous interval with
the smallest $\Gscore_{[a:b]}$ and replace it with a bottleneck module: a
down-projection, a SiLU activation and an up-projection at a $4\times$ reduction,
with a residual connection and layer normalization, trained on hidden-state pairs
from the original model to minimize mean squared error. For mixed-precision
quantization we rank layers by $\Gscore_\ell$ and preserve the highest-scoring
layers in higher precision. Because $\Gscore_\ell$ is computed once from the
unquantized model, the same scores can be reused across bit-widths, group sizes
and quantizers without recomputation.

\section{Geometric Characterization of the Score}
\label{sec:theory}

Bi-Lipschitz maps formalize the idea that a transformation preserves the relative
geometry of data points, by bounding how much distances can distort. A function
$f:(X,d_X)\rightarrow(Y,d_Y)$ is $\kappa$-bi-Lipschitz if there exists
$\kappa \geq 1$ such that for all $p,q \in X$,
\begin{equation} \label{eq:bi-lip}
    \frac{1}{\kappa}d_X(p, q) \;\leq\; d_Y(f(p), f(q)) \;\leq\; \kappa\, d_X(p, q).
\end{equation}
This section makes precise how $\Gscore$ relates to $\kappa$. Proofs are given in
Appendix~\ref{app:proofs}.

\subsection{Setting}

The Laplacian component of the precision matrix encodes an undirected graph that
can be read as a graph-based manifold, in which each node is a sample embedding
and each edge a pairwise conditional dependency. We work on this manifold under
the following assumptions.

\begin{assumption}
\label{as:all}
We assume throughout that \textup{(i)} node $p$ at layer $\ell-1$ and node $p$ at
layer $\ell$ refer to the same calibration sample, so the layer map acts as the
identity on node indices and changes only the metric; \textup{(ii)} distances are
measured in the regularized resistance metric induced by the layer's own
precision matrix, $\dR_\ell(p,q) = (\epq^{\top}(\Th^{(\ell)})^{-1}\epq)^{1/2}$,
which is a genuine metric because $(\Th^{(\ell)})^{-1}\succ 0$; and \textup{(iii)}
all layers use the same $N$, $k$, sparsification ratio and $\sigma^2$.
\end{assumption}

Effective resistance is the natural distance here because it captures both local
and global connectivity, with lower resistance indicating higher connectivity
\citep{ellens2011effective}. Under Assumption~\ref{as:all} the layer map is
$f_\ell : (V,\dR_{\ell-1}) \to (V,\dR_{\ell})$, and \eqref{eq:bi-lip} implies
that its bi-Lipschitz constant is
\begin{equation}
\label{eq:kappa}
\kappa_\ell \;=\; \max\left\{
\max_{p\neq q}\frac{\dR_\ell(p,q)}{\dR_{\ell-1}(p,q)},\;
\max_{p\neq q}\frac{\dR_{\ell-1}(p,q)}{\dR_\ell(p,q)}
\right\} \;\geq\; 1 .
\end{equation}

\subsection{The Constant Direction Carries No Distortion}

\begin{lemma}
\label{lem:inert}
Under Assumption~\ref{as:all}(iii), $\one$ is a common eigenvector of every
$\Th^{(\ell)}$ with eigenvalue $\sigma^{-2}$. Consequently $\lambda = 1$ is a
generalized eigenvalue of every pencil $(\Th^{(\ell)},\Th^{(\ell')})$ with
eigenvector $\one$, it contributes zero to \eqref{eq:llmgd}, and each
$(\Th^{(\ell)})^{-1}$ preserves the splitting
$\R^N = \mathrm{span}(\one)\oplus\one^{\perp}$.
\end{lemma}

Difference vectors $\epq$ always lie in $\one^\perp$. Relaxing a maximum over
$\{\epq\}$ to a maximum over $\one^\perp$ is a genuine relaxation and is in general
strict, since the extremizers of the ratio of the two inverse quadratic forms are
in general not differences of two basis vectors; that slack is why
Proposition~\ref{prop:node} is an inequality. Lemma~\ref{lem:inert} shows that
the further step from $\one^\perp$ to all of $\R^N$ costs nothing, because the
extra direction carries $\lambda = 1$, which is the benefit of the
Laplacian-plus-identity construction.

\subsection{Two Norms of a Single Log-Spectrum}

\begin{definition}[Thompson metric]
$\dT(\Th_X,\Th_Y) = \|v\|_\infty = \max_i |\log \lambda_i|$, with $v$ as in
Definition~\ref{def:llmgd}.
\end{definition}

\begin{proposition}[The Thompson metric is the log distortion]
\label{prop:thompson}
Let $q_\ell(u) = u^\top(\Th^{(\ell)})^{-1}u$, and let $\tilde\kappa$ be the
smallest constant $c\ge 1$ with
$c^{-1}q_{\ell-1}(u) \le q_\ell(u) \le c\,q_{\ell-1}(u)$ for all $u\in\R^N$. Then
$\log\tilde\kappa = \dT(\Th^{(\ell-1)},\Th^{(\ell)})$. The identity is exact and
involves no relaxation.
\end{proposition}

This is a standard property of the Thompson metric
\citep{bhatia2007positive, lemmens2012nonlinear}; we state it in the notation used
here because the results that follow build on it.

\begin{proposition}[Node-restricted distortion]
\label{prop:node}
With $\kappa_\ell$ as in \eqref{eq:kappa},
$2\log\kappa_\ell \le \dT(\Th^{(\ell-1)},\Th^{(\ell)})$. Let
$\lambda^\star\in\{\lambda_{\min},\lambda_{\max}\}$ be an extreme generalized
eigenvalue with $|\log\lambda^\star| = \dT$, and $E_{\lambda^\star}$ its
generalized eigenspace. Equality holds if and only if, for some such
$\lambda^\star$, a difference vector $\epq$ lies in
$\Th^{(\ell-1)}E_{\lambda^\star}$; the extremizers of $q_\ell/q_{\ell-1}$ are the
vectors $\Th^{(\ell-1)}x$ with $x\in E_{\lambda^\star}$, not $x$ itself. The factor of $2$ appears because effective resistance is a squared
distance.
\end{proposition}

\begin{proposition}[Norm equivalence]
\label{prop:equiv}
For all $\Th_X,\Th_Y\in\Sp^N$,
$\dT(\Th_X,\Th_Y) \le \Gscore(\Th_X,\Th_Y) \le \sqrt{N}\,\dT(\Th_X,\Th_Y)$, and
both constants are attained over $\Sp^N$. If in addition
$\Th_X\one = \Th_Y\one = \sigma^{-2}\one$, as for every pair of precision
matrices built in Section~\ref{sec:method}, then
$\Gscore(\Th_X,\Th_Y)\le\sqrt{N-1}\,\dT(\Th_X,\Th_Y)$, and this constant is
attained within that class. Combining with Proposition~\ref{prop:node},
$\log\kappa_\ell \le \tfrac12\dT(\Th^{(\ell-1)},\Th^{(\ell)}) \le
\tfrac12\Gscore_\ell$.
\end{proposition}

\begin{remark}[Why the $\ell_2$ member]
\label{rem:why}
Propositions \ref{prop:thompson} to \ref{prop:equiv} show that the quantity a
bi-Lipschitz analysis calls for is governed by $\dT$, which equals
$\log\tilde\kappa$ exactly and bounds $2\log\kappa_\ell$. They also show that
$\dT$ and the quantity we compute, $\Gscore$, are the $\ell_\infty$ and $\ell_2$
norms of the same log-spectrum, equivalent up to $\sqrt{N}$. One could therefore compute
$\dT$ directly and obtain the exact quadratic-form distortion. Our reason for computing $\Gscore$ instead is
statistical rather than geometric: $\dT$ is determined by a single extreme
generalized eigenvalue, which is typically among the least stable spectral statistics of a
precision matrix estimated from $D$ signals on $N$ nodes, whereas $\Gscore$
aggregates the full spectrum. Figure~\ref{fig:spectra} in Appendix~\ref{app:permodel} shows the spectra in
question: the bulk is concentrated near $\log\lambda = 0$ while the extremes are
far from it, so the two statistics read very different parts of the same
distribution. We note that this is an argument rather than a measurement: we have
not compared the across-seed variance of the two statistics directly, and
Section~\ref{sec:limits} lists this as an open item.
\end{remark}

\subsection{From Distortion to Quantization Sensitivity}

Propositions \ref{prop:thompson} to \ref{prop:equiv} bear most directly on the
pruning criterion. A block with small $\Gscore_{[a:b]}$ is close to an isometry
in the induced metric, which makes it a candidate for replacement by a small
trained module (Section~\ref{sec:prune}). The quantization criterion needs one
further step, because deforming the data manifold and amplifying parameter noise
are not the same property. The following result is the closest connection the
geometry provides.

\begin{proposition}[Damage to a layer's own geometry]
\label{prop:damage}
Let $\tilde\Th^{(\ell)}$ be the precision matrix estimated from the outputs of
layer $\ell$ after that layer is quantized, and let $\tilde\dR_\ell$ be the
resistance metric it induces. Then for every pair $p \neq q$,
\begin{equation}
\label{eq:amplify}
\left|\log\frac{\tilde\dR_\ell(p,q)}{\dR_\ell(p,q)}\right|
\;\le\; \tfrac12\,\dT\!\left(\Th^{(\ell)},\tilde\Th^{(\ell)}\right)
\;\le\; \tfrac12\,\Gscore\!\left(\Th^{(\ell)},\tilde\Th^{(\ell)}\right).
\end{equation}
\end{proposition}

Proposition~\ref{prop:damage} is Proposition~\ref{prop:thompson} applied to the
clean and quantized precision matrices of the same layer, with the factor
$\tfrac12$ because resistance is a squared distance. It says that the geometric
damage quantization does to a layer is controlled by an \LLMGD{} distance,
measured between the layer's clean and quantized representations rather than
between its input and its output.

The statement is local to layer $\ell$. Composing per-layer constants over depth
would give an exponential of a sum of scores, vacuous at realistic depths, so we
treat the prominence of the early layers in Section~\ref{sec:predict} as an
empirical observation rather than a prediction of the theory.

\begin{remark}[What the analysis does and does not establish]
\label{rem:scope}
Propositions~\ref{prop:thompson} to \ref{prop:damage} are statements about the
geometry that \LLMGD{} measures: they identify the Thompson metric as the exact
log distortion of the quadratic forms, bound the node-restricted bi-Lipschitz
constant by it, and bound the damage quantization does to a layer's own
representation by an \LLMGD{} distance. They do not derive the criterion we
actually use. Ranking layers by $\Gscore_\ell$, the distance between a layer's
input and output, rests on the additional hypothesis that layers deforming their
input more also suffer a larger $\Th^{(\ell)}\!\to\tilde\Th^{(\ell)}$ perturbation
at a fixed quantization budget. That hypothesis is empirical, and
Sections~\ref{sec:predict} and \ref{sec:quant} test it directly. All distortion is
measured in the resistance metrics induced by each layer's own $k$-NN graph rather
than in the ambient Euclidean geometry.
\end{remark}

\section{Agreement with Per-Layer Quantization Sensitivity}
\label{sec:predict}

We separate two questions that are often merged: whether a criterion ranks layers
correctly, and whether acting on that ranking helps. This section addresses the
first, and Section~\ref{sec:quant} the second.

\paragraph{Ground truth.} For each model we quantize one layer at a time, leaving
all others in FP16, and record the resulting WikiText-2 perplexity increase. This
gives a per-layer sensitivity vector against which any criterion can be scored.
Obtaining it requires one full evaluation pass per layer, so we report the
correlation for one model and the top-1 identification for three, rather than for
the full suite used in Section~\ref{sec:quant}.

\begin{table}[t]
  \caption{Pearson correlation between layer sensitivity criteria and empirical
  per-layer quantization sensitivity, defined as the perplexity increase from
  quantizing each layer individually, on Llama-2-7B. Higher $|r|$ indicates
  stronger agreement. The distribution is heavy-tailed, since layer 1 alone
  accounts for a $+1241\%$ increase, so these coefficients are influenced
  disproportionately by that layer and are evidence about the top of the ranking
  rather than about its full ordering.}
  \label{tab:correlation}
  \centering
  \begin{small}
  \begin{tabular}{lccc}
    \toprule
    Criterion & Quantization-free & Pearson $r$ & $p$-value \\
    \midrule
    DeltaLoss \citep{cheng2025signroundv2}      & \xmark & 0.995 & 8.8e-32\\
    \textbf{\LLMGD{} (ours)}                    & \cmark & \textbf{0.865} & \textbf{1.7e-10}\\
    KurtBoost \citep{huang2025sensiboost}       & \cmark & 0.605 & 2.4e-4 \\
    SensiBoost \citep{huang2025sensiboost}      & \xmark & 0.397 & 0.024  \\
    Cosine similarity                           & \cmark & $-$0.311 & 0.083\\
    Weight quantization error                   & \xmark & $-$0.147 & 0.422\\
    \bottomrule
  \end{tabular}
  \end{small}
\end{table}

As shown in Table~\ref{tab:correlation}, \LLMGD{} attains $r{=}0.865$ on
Llama-2-7B, the highest among the quantization-free criteria in this table. DeltaLoss attains $r{=}0.995$, but this agreement is expected:
DeltaLoss is a first-order estimate, computed on the quantized model, of the same
loss increase that the ground truth measures directly, and it is tied to a
specific quantization configuration. The sign of the cosine coefficient is the expected one, since high similarity
means little change and therefore low sensitivity; what is weak is its magnitude
and significance, which is consistent with the view that pointwise similarity
measures capture little of the geometric structure relevant to quantization
robustness.

\paragraph{Identifying the single most sensitive layer.} Correlation over a full ranking can hide failure at the top, which is where
allocation operates. On Llama-2-7B, quantizing layer 1 alone increases perplexity
from 5.28 to 70.82, and \LLMGD{} ranks it first while four of five baselines do
not. Across
the three models for which we computed per-layer ground truth, \LLMGD{} and
DeltaLoss identify the most sensitive layer in all three, SensiBoost in one, and
cosine similarity, KurtBoost and weight quantization error in none. With three
models this is a small sample and we treat it as corroborating rather than
decisive.

\section{Mixed-Precision Quantization}
\label{sec:quant}

\subsection{What Each Criterion Requires at Computation Time}

Layer-sensitivity criteria are usually compared only on accuracy, but they differ
substantially in what they need in order to be computed at all. A criterion is
\emph{quantization-free} if it needs neither a quantized model nor a
quantization operator, and so can be reused across bit-widths, group sizes and
quantizers without recomputation;
it is \emph{gradient-free} if it needs only forward passes.
Table~\ref{tab:taxonomy} places the ten criteria along these axes, and the
column groups of Table~\ref{tab:restore} follow it.
\LLMGD{} sits in the least demanding cell, with cosine similarity and KurtBoost.
Fisher and the HAWQ-V2 trace need gradient or second-order information but no
quantizer; SensiBoost and weight quantization error need a quantizer but no
gradients; DeltaLoss, HAWQ $\Omega$ and AutoQuantize need both.

\begin{table}[t]
  \caption{The ten layer-sensitivity criteria we evaluate, organized by what each
  requires at computation time. Quantization-free criteria need neither a
  quantized model nor a quantization operator, so their scores can be reused
  across quantization configurations.
  Gradient-free criteria need only forward passes.}
  \label{tab:taxonomy}
  \centering
  \begin{small}
  \begin{tabular}{llcc}
    \toprule
    Criterion & Signal used & Quantization-free & Gradient-free \\
    \midrule
    \textbf{\LLMGD{} (ours)} & hidden-state manifold geometry & \cmark & \cmark \\
    Cosine similarity        & angular change in residual stream & \cmark & \cmark \\
    KurtBoost \citep{huang2025sensiboost}  & weight kurtosis & \cmark & \cmark \\
    \midrule
    Fisher \citep{kim2024squeezellm}       & diagonal Fisher proxy & \cmark & \xmark \\
    HAWQ-V2 trace \citep{dong2020hawqv2}   & Hessian trace & \cmark & \xmark \\
    \midrule
    SensiBoost \citep{huang2025sensiboost} & output error under quantized weights & \xmark & \cmark \\
    HAWQ $\Omega$ \citep{dong2020hawqv2}    & trace $\times$ weight perturbation & \xmark & \xmark \\
    AutoQuantize \citep{nvidia2024modelopt} & gradient-based format score & \xmark & \xmark \\
    DeltaLoss \citep{cheng2025signroundv2} & first-order loss change & \xmark & \xmark \\
    Weight quantization error              & $\|W - Q(W)\|$ & \xmark & \cmark \\
    \bottomrule
  \end{tabular}
  \end{small}
\end{table}

\subsection{Protocol}

We evaluate all ten criteria under a progressive restore protocol on 24 models
from 1.3B to 32B parameters, covering the Qwen, Llama, Mistral, Falcon, OLMo,
Granite, Phi, DeepSeek, Gemma and OPT families. Each model is first quantized
throughout with HQQ \citep{badri2023hqq} at 3-bit precision with group size 64. We
then restore layers to FP16 one at a time in the order given by the criterion
under test, recording WikiText-2 perplexity after each restoration, and report the
number of restorations needed to come within $1.10\times$ and $1.05\times$ of the
FP16 baseline. Fewer restored layers indicates a better ranking, since the
criterion has identified the layers that matter with less of the model held at
high precision.

All criteria are evaluated on the same quantized models with the same restore
semantics, so differences in the reported layer counts are attributable to the
ranking alone. Restoring to FP16 isolates the ranking from any bit-allocation
solver, and since such solvers consume a ranking, a better ordering helps them too.

\subsection{Layer Budget at Matched Quality}

\begin{table}[p]
  \caption{Progressive restore under HQQ 3-bit quantization with group size 64. Each
  entry is the number of layers that must be restored to FP16, in the order given by
  that criterion, before WikiText-2 perplexity falls within the stated factor of the
  FP16 baseline. Lower is better and the best entries in each row, including
  ties, are bold; $L$ is the
  total depth. Criteria are grouped by what they require at computation time, as in
  Table~\ref{tab:taxonomy}. The two Hessian-based criteria could not be run on
  Qwen3-32B (\texttt{--}); that row is shown for completeness, and all means and
  per-model comparisons use the 23 models on which every criterion was run.}
  \label{tab:restore}
  \centering
  \begin{scriptsize}
  \setlength{\tabcolsep}{3.1pt}
  \begin{tabular}{lr|ccc|cc|ccccc}
    \toprule
    & & \multicolumn{5}{c|}{Quantization-free} & \multicolumn{5}{c}{Quantization-dependent} \\
    \cmidrule(lr){3-7}\cmidrule(lr){8-12}
    & & \multicolumn{3}{c|}{Gradient-free} & \multicolumn{2}{c|}{Gradient-based} & \multicolumn{5}{c}{} \\
    \cmidrule(lr){3-5}\cmidrule(lr){6-7}
    Model & $L$ & \textbf{LLMGD} & Cos & Kurt & Fish & Trace & Sensi & AutoQ & Delta & QErr & $\Omega$ \\
    \midrule
    \multicolumn{12}{c}{\textit{Target: perplexity} $\leq 1.10\times$ \textit{FP16 baseline}} \\
    \midrule
    OPT-1.3B        & 24 & 18 & 19 & 18 & 19 & \textbf{16} & 18 & 17 & 19 & 18 & \textbf{16} \\
    R1-Qwen-1.5B    & 28 & \textbf{12} & 23 & 14 & 20 & 21 & 17 & 19 & 20 & 16 & 21 \\
    Gemma-2-2B      & 26 & 18 & 18 & 19 & 19 & 19 & \textbf{17} & 19 & 19 & 19 & 19 \\
    OPT-2.7B        & 32 & 26 & 29 & 22 & 23 & 21 & 24 & \textbf{20} & 22 & 23 & \textbf{20} \\
    Phi-3-mini      & 32 & 24 & 24 & 22 & 22 & \textbf{21} & 29 & \textbf{21} & 23 & 29 & \textbf{21} \\
    Qwen3.5-4B      & 32 & 10 & \textbf{8} & 9 & 10 & 10 & 11 & 10 & 14 & 12 & 13 \\
    DS-Math-7B      & 30 & \textbf{7} & \textbf{7} & 8 & 8 & 8 & 21 & 8 & 9 & 29 & 8 \\
    Mistral-7B-I    & 32 & \textbf{1} & 2 & 3 & \textbf{1} & 8 & 13 & \textbf{1} & 8 & 5 & 9 \\
    Qwen2.5-7B-I    & 28 & 10 & 12 & 11 & 12 & \textbf{7} & \textbf{7} & 10 & 11 & \textbf{7} & \textbf{7} \\
    Llama-2-7B      & 32 & \textbf{2} & 3 & \textbf{2} & \textbf{2} & \textbf{2} & 27 & \textbf{2} & 7 & 31 & \textbf{2} \\
    OLMo-2-7B       & 32 & 15 & 20 & 18 & 17 & \textbf{13} & \textbf{13} & 16 & 18 & 14 & \textbf{13} \\
    Falcon3-7B      & 28 & 7 & 7 & 7 & 7 & \textbf{6} & 7 & 7 & 11 & 9 & \textbf{6} \\
    R1-Qwen-7B      & 28 & 15 & 16 & 16 & 16 & 10 & \textbf{8} & 17 & 13 & 10 & 9 \\
    Llama-3.1-8B    & 32 & \textbf{17} & 18 & \textbf{17} & 18 & \textbf{17} & 31 & 18 & 18 & 25 & \textbf{17} \\
    Llama-3.1-8B-I  & 32 & 15 & 15 & \textbf{14} & 15 & 15 & 29 & 15 & 15 & 25 & \textbf{14} \\
    R1-Llama-8B     & 32 & 16 & 18 & 20 & 16 & 16 & 31 & 16 & 18 & 27 & \textbf{15} \\
    Granite-3.3-8B  & 40 & 23 & 25 & 24 & \textbf{21} & 23 & 24 & 24 & 24 & 24 & 22 \\
    Qwen3-8B-B      & 36 & 20 & 21 & \textbf{18} & 20 & \textbf{18} & \textbf{18} & 19 & \textbf{18} & 25 & \textbf{18} \\
    Qwen3-8B        & 36 & \textbf{14} & 18 & 20 & 15 & 15 & \textbf{14} & 16 & 25 & 19 & 15 \\
    Qwen3.5-9B-B    & 32 & 13 & 14 & 15 & \textbf{12} & 20 & 18 & \textbf{12} & 13 & 21 & 21 \\
    Qwen3.5-9B      & 32 & 6 & 9 & 10 & 8 & 5 & \textbf{4} & 8 & 7 & 6 & 5 \\
    R1-Qwen-14B     & 48 & \textbf{21} & 24 & 24 & 23 & \textbf{21} & \textbf{21} & 22 & 26 & 22 & \textbf{21} \\
    Qwen3-14B       & 40 & \textbf{4} & 16 & 9 & \textbf{4} & \textbf{4} & 10 & 5 & 32 & 33 & \textbf{4} \\
    Qwen3-32B       & 64 & 11 & 9 & 17 & \textbf{4} & -- & \textbf{4} & \textbf{4} & 25 & 18 & -- \\
    \midrule
    Mean (23 models) & & \textbf{13.65} & 15.91 & 14.78 & 14.26 & 13.74 & 17.91 & 14.00 & 16.96 & 19.52 & 13.74 \\
    \midrule
    \multicolumn{12}{c}{\textit{Target: perplexity} $\leq 1.05\times$ \textit{FP16 baseline}} \\
    \midrule
    OPT-1.3B        & 24 & 21 & 20 & 21 & 21 & 21 & 21 & \textbf{19} & 21 & 20 & \textbf{19} \\
    R1-Qwen-1.5B    & 28 & \textbf{15} & 25 & 18 & 24 & 27 & 19 & 22 & 24 & 25 & 27 \\
    Gemma-2-2B      & 26 & 22 & 23 & 23 & 22 & 23 & \textbf{20} & 22 & 22 & 23 & 23 \\
    OPT-2.7B        & 32 & 28 & 30 & 28 & 27 & 27 & 27 & 27 & 27 & 27 & \textbf{26} \\
    Phi-3-mini      & 32 & 28 & 29 & 27 & \textbf{26} & \textbf{26} & 31 & \textbf{26} & 27 & 31 & \textbf{26} \\
    Qwen3.5-4B      & 32 & \textbf{16} & 22 & 19 & 22 & 24 & 18 & 17 & 25 & 24 & 21 \\
    DS-Math-7B      & 30 & \textbf{15} & 17 & 23 & \textbf{15} & 18 & 23 & \textbf{15} & 22 & 29 & 18 \\
    Mistral-7B-I    & 32 & \textbf{13} & 14 & \textbf{13} & 15 & 15 & 25 & 14 & 15 & 14 & 15 \\
    Qwen2.5-7B-I    & 28 & 17 & 21 & 20 & 19 & \textbf{15} & 16 & 17 & 19 & \textbf{15} & \textbf{15} \\
    Llama-2-7B      & 32 & 15 & 15 & 15 & 15 & \textbf{14} & 27 & 15 & 16 & 31 & \textbf{14} \\
    OLMo-2-7B       & 32 & 24 & 26 & 26 & 23 & 21 & \textbf{20} & 22 & 25 & 23 & 21 \\
    Falcon3-7B      & 28 & 16 & 17 & 18 & 17 & \textbf{14} & 16 & 16 & 18 & 19 & 15 \\
    R1-Qwen-7B      & 28 & 20 & 26 & 19 & 23 & 25 & 16 & 23 & 20 & \textbf{15} & 25 \\
    Llama-3.1-8B    & 32 & 25 & \textbf{24} & \textbf{24} & \textbf{24} & \textbf{24} & 31 & \textbf{24} & \textbf{24} & 26 & \textbf{24} \\
    Llama-3.1-8B-I  & 32 & 23 & \textbf{22} & 23 & 23 & \textbf{22} & 31 & 24 & 23 & 25 & \textbf{22} \\
    R1-Llama-8B     & 32 & 23 & 25 & 26 & 25 & 23 & 31 & 25 & 25 & 28 & \textbf{22} \\
    Granite-3.3-8B  & 40 & 30 & 29 & \textbf{28} & 29 & 29 & 29 & 29 & 29 & 32 & 29 \\
    Qwen3-8B-B      & 36 & 28 & 29 & 27 & 27 & \textbf{25} & 26 & 28 & \textbf{25} & \textbf{25} & \textbf{25} \\
    Qwen3-8B        & 36 & \textbf{21} & 29 & 28 & 23 & 24 & 22 & 25 & 33 & 25 & 25 \\
    Qwen3.5-9B-B    & 32 & 23 & 23 & 24 & \textbf{20} & 22 & 27 & 21 & \textbf{20} & 26 & 22 \\
    Qwen3.5-9B      & 32 & 15 & 12 & 13 & 14 & \textbf{8} & 10 & 15 & 14 & 14 & \textbf{8} \\
    R1-Qwen-14B     & 48 & 33 & 36 & 36 & 36 & 32 & 34 & 34 & 36 & 35 & \textbf{31} \\
    Qwen3-14B       & 40 & 14 & 24 & 23 & \textbf{13} & \textbf{13} & \textbf{13} & 14 & 34 & 34 & \textbf{13} \\
    Qwen3-32B       & 64 & 24 & 28 & 34 & 18 & -- & \textbf{15} & 17 & 27 & 26 & -- \\
    \midrule
    Mean (23 models) & & \textbf{21.09} & 23.39 & 22.70 & 21.87 & 21.39 & 23.17 & 21.48 & 23.65 & 24.61 & 21.13 \\
    \bottomrule
  \end{tabular}
  \end{scriptsize}
\end{table}

Table~\ref{tab:restore} reports every model and criterion; means and per-model
comparisons use the 23 models on which all ten criteria were run. Four criteria
form the top group at both targets. At $1.10\times$ \LLMGD{} needs 13.65 FP16
layers on average, the Hessian trace and HAWQ $\Omega$ 13.74 and AutoQuantize
14.00; at $1.05\times$ \LLMGD{} needs 21.09, HAWQ $\Omega$ 21.13, the Hessian trace
21.39 and AutoQuantize 21.48. \LLMGD{} thus has the lowest mean at both targets,
though by small margins. A two-sided sign test over models, ties excluded, finds no
significant difference between \LLMGD{} and Fisher, AutoQuantize or either
Hessian criterion at either target ($p \ge 0.09$). \LLMGD{} therefore matches the
strongest criteria we evaluate, and it is the only member of this group that
needs neither gradients nor a quantized model. Three observations qualify and
extend this.

\paragraph{Against criteria with the same requirements.} Cosine similarity and
KurtBoost, like \LLMGD{}, need only the unquantized model and no gradients.
\LLMGD{} needs fewer layers than cosine similarity, the most widely used
criterion computed from hidden states, on 17 of 23 models at $1.10\times$ and 16
of 23 at $1.05\times$ ($p = 0.0001$ and $0.027$), and $14.2\%$ and $9.9\%$ fewer
in total. Against KurtBoost the records are 14/4/5 and 12/5/6 (wins/ties/losses).

\paragraph{Gradient and quantization information do not by themselves help.} The
five quantization-dependent criteria, namely SensiBoost, DeltaLoss, weight
quantization error, AutoQuantize and HAWQ $\Omega$, do not collectively
outperform the quantization-free ones. DeltaLoss requires a quantized model and
gradients through it, placing it in the most demanding cell of
Table~\ref{tab:taxonomy}, and it still needs more FP16 layers than \LLMGD{} on 12
of 23 models at the $1.05\times$ target and fewer on 7. This is consistent with
DeltaLoss correlating almost perfectly with per-layer sensitivity in
Section~\ref{sec:predict}: a criterion can rank isolated single-layer damage
accurately and still order the restore sequence poorly, since the two tasks
differ once several layers have been restored.

\paragraph{Where competing criteria do better.} The two HAWQ-V2 criteria win more
individual models than \LLMGD{}. At $1.05\times$ HAWQ $\Omega$ needs fewer layers
on 16 of 23 models and the Hessian trace on 14, against 7 for \LLMGD{} in each
comparison; their means stay comparable because \LLMGD{}'s wins are larger. Both
require second-order information and could not be run on Qwen3-32B, where
\LLMGD{} also trails Fisher, SensiBoost and AutoQuantize (11 FP16 layers at
$1.10\times$ against 4).

\subsection{Perplexity at a Fixed Layer Budget}

Progressive restore asks how many layers reach a target; the complementary
question is what perplexity is achieved at a fixed budget. We preserve the top
$k \in \{1,4,8,12\}$ layers in FP16 and quantize the rest to INT4, comparing
\LLMGD{} against cosine similarity and random selection.

Figure~\ref{fig:ppl} in Appendix~\ref{app:permodel} reports the grid. Random selection is consistently worse
than both informed criteria at every budget and on nearly every model, which
establishes that the choice of which layers to preserve matters and not merely
how many. This is the necessary control for any sensitivity criterion, and
without it a gap between two criteria would be difficult to interpret.
\LLMGD{}-guided selection achieves lower perplexity than cosine similarity in the
majority of settings, across families, scales and budgets, although the two are
close on several models and cosine is ahead on a few. The advantage holds at
$k{=}1$, where the entire decision reduces to identifying a single layer, which
is the setting Section~\ref{sec:predict} addresses directly.

\subsection{Memory at Matched Quality}
\label{sec:memory}

The layer counts in Table~\ref{tab:restore} translate directly into deployed
model size, since every layer left in FP16 forgoes the compression that layer
would otherwise contribute. Table~\ref{tab:memory} converts them, over the same
23 models used for the means of Table~\ref{tab:restore}. Weight memory is computed analytically as packed 3-bit weights plus
per-group scales and zero points, the retained FP16 layers, and the embeddings,
which is the quantity usually reported for post-training quantization.

\begin{table}[t]
  \caption{Weight memory of the mixed-precision models selected at each quality
  target, derived from the layer counts of Table~\ref{tab:restore} over the same
  23 models (mean FP16 weight memory 13.34 GiB). Uniform 3-bit compresses
  furthest but reaches neither target on any model, so it appears as a
  reference point rather than as a competing configuration. FP16-layer
  percentages are pooled over models (total retained layers over total layers),
  and sizes are means over models.}
  \label{tab:memory}
  \centering
  \begin{small}
  \begin{tabular}{llcccc}
    \toprule
    Target & Selection & FP16 layers & Size (GiB) & Compression & Memory saved \\
    \midrule
    \textendash{} & FP16 (reference)  & 100\%  & 13.34 & 1.00$\times$ & \textendash{} \\
    \textendash{} & Uniform HQQ 3-bit & 0\%    & 4.28  & 3.12$\times$ & 67.9\% \\
    \midrule
    \multirow{2}{*}{$\leq 1.10\times$} & Cosine similarity & 49.2\% & 8.37 & 1.59$\times$ & 37.3\% \\
     & \textbf{\LLMGD{}} & \textbf{42.2\%} & \textbf{7.71} & \textbf{1.73$\times$} & \textbf{42.2\%} \\
    \midrule
    \multirow{2}{*}{$\leq 1.05\times$} & Cosine similarity & 72.3\% & 10.60 & 1.26$\times$ & 20.6\% \\
     & \textbf{\LLMGD{}} & \textbf{65.2\%} & \textbf{9.96} & \textbf{1.34$\times$} & \textbf{25.3\%} \\
    \bottomrule
  \end{tabular}
  \end{small}
\end{table}

Measured as a fraction of the memory that can be removed at all, \LLMGD{} removes
$13\%$ more than cosine similarity at the $1.10\times$ target and $23\%$ more at
$1.05\times$. That the margin widens as the quality bar tightens is the same
pattern visible in the layer counts, expressed in the units a deployment cares
about. Uniform 3-bit quantization compresses further than either mixed
configuration, removing $67.9\%$ of weight memory, but reaches neither target on
any of the 24 models, which is the trade the mixed-precision setting exists to
make.

Appendix~\ref{app:latency} reports prefill latency for these configurations. In
summary, a mixed model is faster than the uniform 3-bit model it replaces,
because layers retained in FP16 also avoid the dequantization the 3-bit backend
performs on every forward pass, and latency does not separate the two selection
criteria.

\paragraph{Sample size, stability and cost.} \LLMGD{} is a property of a sample
cloud, so it needs enough samples for the weighted $k$-NN graph to resolve the
global connectivity of the representation and not merely local neighborhoods. At
a few hundred to a thousand samples we observed the layer ordering to move with
$k$ and the sparsification level, and to become less sensitive to these settings
as $N$ grew. We have not quantified this, but it is why we use $N=20{,}000$
rather than the few hundred samples typical of calibration-based criteria. At
that size, on three models we checked, the layers the restore protocol needs to
reach either target are identical for $k \in \{20, 30, 50\}$. Large $N$ is affordable: from
extracted hidden states a layer pair costs $32$ seconds at $N=20{,}000$ on GPU
(Appendix~\ref{app:hyper}). The cost is paid
once per model, and the same scores can be reused for every bit-width, group size
and quantizer, whereas the quantization-dependent criteria must be recomputed for
each configuration and the gradient-based ones also require backward passes.

\subsection{Downstream Reasoning Benchmarks}
\label{sec:reasoning}

Perplexity does not establish that multi-step reasoning survives quantization, so
we also evaluate mathematical reasoning on DeepSeek-R1-Distill-Qwen-1.5B,
comparing FP16, uniform INT4, and \LLMGD{}-guided mixed precision with the four
highest-\LLMGD{} layers in FP16 (Table~\ref{tab:reasoning}). Preserving four
layers recovers $87\%$ of the GSM8K and $60\%$ of the MATH500 accuracy lost to
uniform INT4, and 3 of the 4 AIME 2024 problems it loses.

\begin{table}[t]
  \caption{Reasoning benchmark results for DeepSeek-R1-Distill-Qwen-1.5B under
  FP16, INT4 and \LLMGD{}-guided mixed precision, with the top 4
  \LLMGD{}-ranked layers kept in FP16. AIME refers to AIME 2024.}
  \label{tab:reasoning}
  \centering
  \begin{small}
  \begin{tabular}{lccc}
    \toprule
    Precision & GSM8K & MATH500 & AIME \\
    \midrule
    FP16                        & 0.7904 & 0.718 & 0.300 \\
    Uniform INT4                & 0.7354 & 0.624 & 0.167 \\
    \LLMGD{} mixed (top-4 FP16) & \textbf{0.7835} & \textbf{0.680} & \textbf{0.267} \\
    \bottomrule
  \end{tabular}
  \end{small}
\end{table}

\begin{figure}[t]
  \centering
  \includegraphics[width=0.6\linewidth]{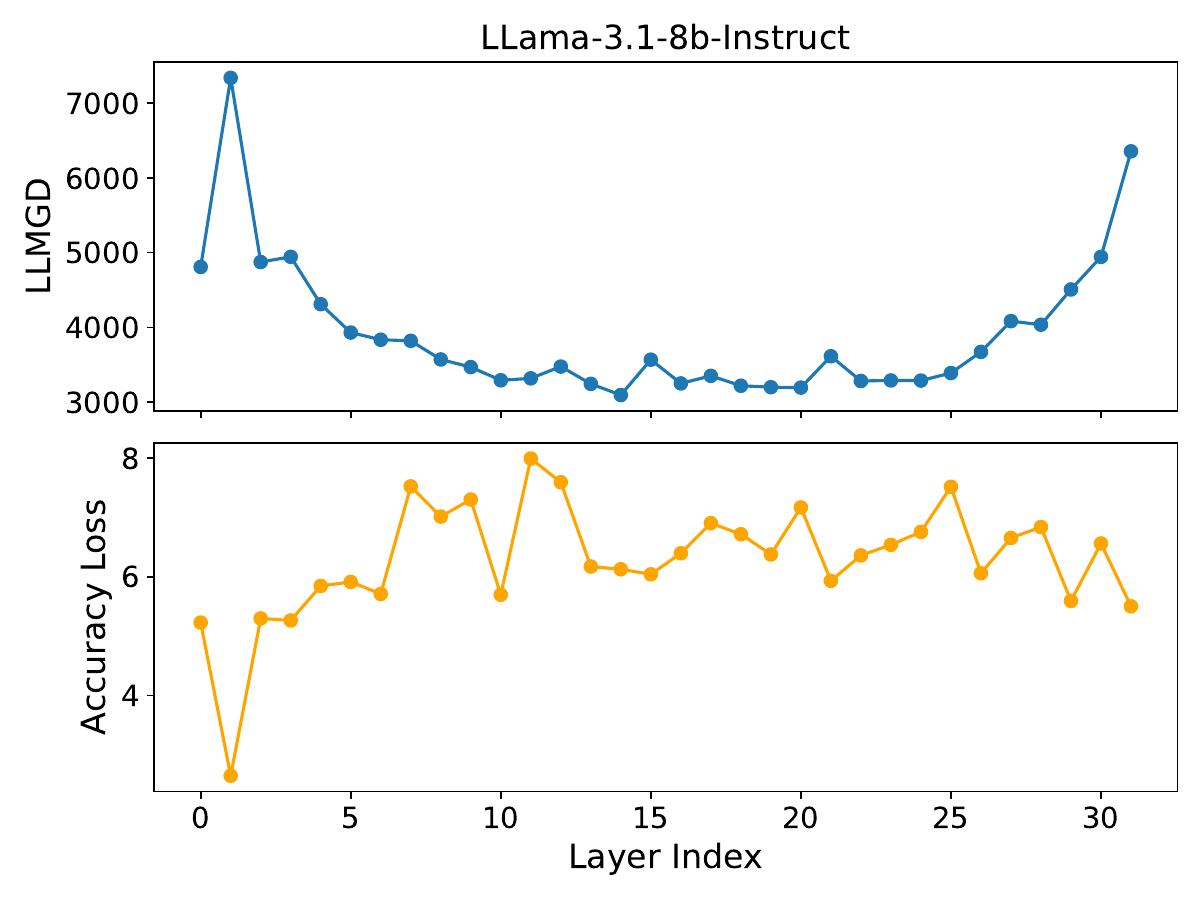}
  \includegraphics[width=0.6\linewidth]{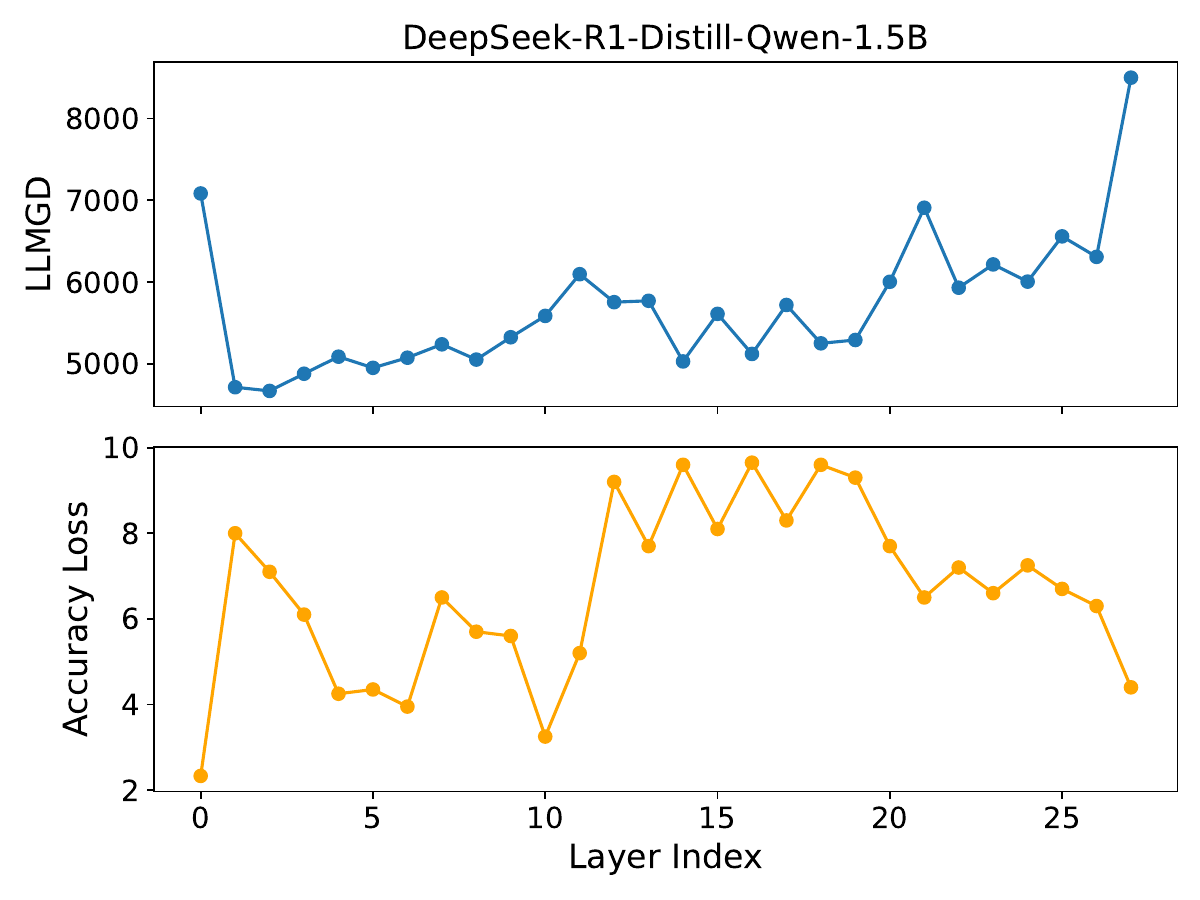}
  \caption{Layerwise reasoning sensitivity analysis on Llama-3.1-8B-Instruct and
  DeepSeek-R1-Distill-Qwen-1.5B. For each model, the top panel shows the squared
  score $\Gscore_\ell^2$ of each layer, which orders layers identically to
  $\Gscore_\ell$, and the bottom panel shows the relative GSM8K accuracy loss
  when only that layer is preserved in FP16 and all remaining layers are
  quantized to INT4. Layers are indexed from 0.}
  \label{fig:reason}
\end{figure}

\paragraph{Layerwise reasoning sensitivity.} We also repeat the single-layer
protocol with a reasoning objective on GSM8K-Test, using chain-of-thought
prompting with chat templates and controlled decoding, on
DeepSeek-R1-Distill-Qwen-1.5B and Llama-3.1-8B-Instruct. For each run exactly one
layer is kept in FP16 while all others are quantized to INT4, and we measure the
relative accuracy drop
\begin{equation}
\text{Accuracy Loss} \;=\;
\frac{\text{Acc}_{\mathrm{fp16}} - \text{Acc}_{\mathrm{quantized}}}{\text{Acc}_{\mathrm{fp16}}}\times 100\% .
\end{equation}
As shown in Figure~\ref{fig:reason}, layers with larger \LLMGD{} values tend to yield smaller accuracy loss when
preserved in high precision, which is the direction the ranking hypothesis of
Remark~\ref{rem:scope} assumes, though the relationship is noisy across the
middle of the depth. In
Llama-3.1-8B-Instruct the second layer (layer 1 in Figure~\ref{fig:reason},
which indexes from 0) has the highest \LLMGD{} score, and
preserving it in FP16 yields the smallest GSM8K accuracy loss among all
single-layer settings.

\section{Layer Pruning}
\label{sec:prune}

We conduct pruning experiments on OPT-1.3B and OPT-2.7B. To identify removable
layer intervals we compute blockwise \LLMGD{} over contiguous layer spans using
10{,}000 randomly selected sequences from SlimPajama-6B, a cleaned and
deduplicated subset of RedPajama \citep{soboleva2023slimpajama,
weber2024redpajama}. For a candidate interval, \LLMGD{} is measured between the
input manifold of the first layer and the output manifold of the last, providing
a block-level estimate of cumulative geometric distortion. Following the
layer-replacement protocol of LLM-Streamline \citep{streamline_paper}, a selected
block is removed and replaced with a lightweight module trained to approximate
its behavior, using 50{,}000 further SlimPajama sequences. The module is the
bottleneck described in Section~\ref{sec:method}, with about $2.1$M parameters on
OPT-1.3B and $3.3$M on OPT-2.7B, roughly $4\%$ of a single decoder layer ($50$M
and $79$M respectively), so the parameter saving is essentially that of the
removed layers.
We compare against two baselines, described in Appendix~\ref{app:baselines}:
cosine similarity, which is the interval-selection criterion of LLM-Streamline
and, through the affine reparameterization $1-\cos$, the Block Influence score of
ShortGPT \citep{men2024shortgpt}; and KL divergence.

We report perplexity rather than zero-shot accuracy, on which aggressively pruned
small models can score above the unpruned baseline by collapsing to the majority
class.

\begin{table}[t]
  \caption{Post-pruning perplexity on WikiText-2 for OPT models. Lower is better.
  All configurations use the same replacement module and the same training data.}
  \label{tab:pruning}
  \centering
  \begin{small}
  \begin{tabular}{llccc}
    \toprule
    Model (FP16 PPL) & Layers pruned & \LLMGD{} & Cosine & KL divergence \\
    \midrule
    \multirow{2}{*}{OPT-1.3B (12.65)} & 2 \;(8.3\%)  & \textbf{15.24} & 20.16 & 20.77 \\
                                      & 4 \;(16.7\%) & \textbf{25.45} & 125.85 & 421.95 \\
    \midrule
    \multirow{2}{*}{OPT-2.7B (10.67)} & 4 \;(12.5\%) & \textbf{18.31} & 30.41 & 29.74 \\
                                      & 8 \;(25.0\%) & \textbf{97.76} & 774.90 & 657.98 \\
    \bottomrule
  \end{tabular}
  \end{small}
\end{table}

\LLMGD{} achieves the lowest perplexity in every configuration
(Table~\ref{tab:pruning}). On OPT-1.3B, pruning 4 layers yields 25.45 against
125.85 and 421.95 for cosine similarity and KL divergence, a factor of 5 to 17.
Under 8-layer pruning on OPT-2.7B every criterion degrades substantially from the
unpruned 10.67, but \LLMGD{} reaches 97.76 while both baselines exceed 650. This
experiment covers a single model family at two sizes and is therefore a
considerably narrower result than Section~\ref{sec:quant}.

A small blockwise score identifies a block that acts on the sample geometry
close to an isometry, not one that can simply be bypassed: a block that rotates
or reflects its input leaves the score unchanged while changing the hidden states
later layers consume. An approximately distance-preserving block is one that a
small trained module can plausibly reproduce, which is why the replacement is
part of the protocol; it is held fixed across criteria, so the comparison isolates
the selection.

\section{Limitations}
\label{sec:limits}

\paragraph{Reach of the analysis.} Beyond Remark~\ref{rem:scope}, two gaps are
worth naming. At $N{=}20{,}000$ the factor in $\dT \le \Gscore \le \sqrt{N}\dT$ is
about $141$, so the relation places no constraint on how the two statistics order
layers; their rank correlation would, and we have not measured it. Nor have we
compared their across-seed variance, which Remark~\ref{rem:why} argues for on
statistical grounds.

\paragraph{Properties of the score itself.} \LLMGD{} is symmetric, since
$\log^2\lambda = \log^2(1/\lambda)$, so it does not distinguish expansion from
contraction. With inverse-square weights it is also not scale-invariant: the
$k$-NN topology is unchanged by a rescaling, but the weights scale with the data,
so a layer that only rescales its representation by $c$ receives a score of up to
$2|\log c|\sqrt{N-1}$, which the ridge dampens by an amount that depends on
$\sigma^2$. Hidden-state norms change sharply in the early layers of many models
\citep{sun2024massive}. The Gaussian weighting of Section~\ref{sec:method}
removes this sensitivity, since its bandwidth is set from the data, so rescaling a
layer's hidden states leaves the graph, the weights and $\Gscore$ unchanged; it
gives nearly the same restore results, which indicates that uniform changes of
scale do not drive the rankings. Non-uniform changes, such as a few channels
growing much larger than the rest, are not covered by this argument.

\paragraph{Approximations in the pipeline.} The estimator is a
Laplacian-plus-identity surrogate motivated by \eqref{eq:gsp} rather than its
maximizer. Mean pooling discards token-level geometry, the granularity at which
perplexity is defined; the $k$-NN construction is discontinuous in the data, and
the inverse-square weights grow without bound for near-duplicate sequences, which
a calibration corpus with boilerplate can produce. With $N > D$ the estimator is
well posed only because of the Laplacian-plus-identity structure. We checked the
insensitivity to $k$ on three models only, and have not characterized the
dependence on the sparsification ratio, $\sigma^2$ and the corpus.

\paragraph{Evaluation scope.} The mixed-precision evaluation covers 24 models and
ten families but a single quantizer, HQQ, at a single primary bit-width, and
restores to FP16 rather than allocating true mixed bit-widths under a bit budget.
That the scores can be reused across quantization configurations without
recomputation is a computational property; we have not shown that their quality
transfers to other quantizers or bit-widths. The pruning evaluation covers one
model family at two sizes, and we have not run a replacement-free ablation that
would separate interval selection from recovery training. The per-layer
correlation study covers a single model, because it requires one full evaluation
pass per layer, and the reasoning evaluation covers one model on mathematical
benchmarks only, without a matched-budget control for alternative selections. The
Hessian-based criteria were run with an untuned Hutchinson estimator and could
not be run on the largest model, so Table~\ref{tab:restore} should not be read as
an optimized assessment of HAWQ-V2.

\section{Conclusion}

We proposed \LLMGD{}, a geodesic-distance criterion for layer importance in
large language models, and characterized it as the $\ell_2$ member of a
log-spectrum whose $\ell_\infty$ member is the Thompson metric. Across 24 models
and ten families it reaches a given perplexity target under 3-bit quantization
with as few high-precision layers as the strongest Hessian- and gradient-based
criteria, and clearly fewer than cosine similarity, using only forward passes
through the unquantized model. The HAWQ-V2 criteria win more individual models,
with second-order information that \LLMGD{} does not need. Evaluated
blockwise, the same quantity selects prunable intervals that outperform cosine
similarity and KL divergence on the OPT family.

\section*{Broader Impact Statement}
This work studies criteria for allocating numerical precision within existing
language models. It does not introduce new model capabilities, and its
foreseeable effect is to reduce the memory and energy cost of deploying models
that already exist. We do not identify specific ethical concerns arising from the
method itself beyond those already associated with the underlying models.

\bibliographystyle{plainnat}
\bibliography{references}

\appendix

\section{Proofs}
\label{app:proofs}

Throughout, $\Th_X,\Th_Y\in\Sp^N$, the values $\lambda_1\le\cdots\le\lambda_N$ are
the eigenvalues of $\Th_X^{-1}\Th_Y$, equivalently the generalized eigenvalues of
the pencil $(\Th_Y,\Th_X)$, and $v=(\log\lambda_1,\dots,\log\lambda_N)$. All
$\lambda_i>0$ because $\Th_X^{-1}\Th_Y$ is similar to the positive definite matrix
$\Th_X^{-1/2}\Th_Y\Th_X^{-1/2}$.

\subsection{Proof of Lemma~\ref{lem:inert}}

By definition of a combinatorial Laplacian, $\Lap^{(\ell)}\one = 0$, so
$\Th^{(\ell)}\one = (\Lap^{(\ell)} + \sigma^{-2}I)\one = \sigma^{-2}\one$ for every
$\ell$, using the common $\sigma^2$ of Assumption~\ref{as:all}(iii). Hence for the
pencil $(\Th^{(\ell)},\Th^{(\ell')})$ we have
$\Th^{(\ell)}\one = 1\cdot\Th^{(\ell')}\one$, so $\lambda=1$ is a generalized
eigenvalue with eigenvector $\one$, contributing $\log^2 1 = 0$ to
\eqref{eq:llmgd} and $|\log 1| = 0$ to $\dT$.

Since $\Th^{(\ell)}$ is symmetric and $\one$ is an eigenvector, $\Th^{(\ell)}$
preserves $\one^\perp$, and so does its inverse. Both quadratic forms
$u\mapsto u^\top(\Th^{(\ell)})^{-1}u$ therefore block-diagonalize with respect to
$\R^N = \mathrm{span}(\one)\oplus\one^{\perp}$, with the span-$\one$ block
contributing the single eigenvalue $\lambda=1$. Consequently
\begin{equation}
\dT = \max\big\{|\log 1|,\; \dT\big|_{\one^\perp}\big\} = \dT\big|_{\one^\perp},
\qquad
\Gscore^2 = 0 + \Gscore^2\big|_{\one^\perp},
\end{equation}
so restricting to $\one^\perp$, the subspace in which every difference vector
$\epq$ lies, changes neither quantity. \hfill$\square$

\subsection{Proof of Proposition~\ref{prop:thompson}}

Write $q_X(u) = u^\top\Th_X^{-1}u$ and $q_Y(u) = u^\top\Th_Y^{-1}u$, both positive
definite. The range of the Rayleigh quotient $q_Y(u)/q_X(u)$ over $u\neq 0$ is
$[\mu_{\min},\mu_{\max}]$, where the $\mu_i$ are the eigenvalues of
$(\Th_X^{-1})^{-1}\Th_Y^{-1} = \Th_X\Th_Y^{-1}$. Since $\Th_X\Th_Y^{-1}$ and
$\Th_Y^{-1}\Th_X$ share their spectrum, and
$\Th_Y^{-1}\Th_X = (\Th_X^{-1}\Th_Y)^{-1}$, we obtain $\mu_i = 1/\lambda_i$.

The smallest $c\ge1$ satisfying $c^{-1}q_X \le q_Y \le c\,q_X$ for all $u$ is
therefore
\begin{equation}
\tilde\kappa
= \max\big\{\mu_{\max},\, \mu_{\min}^{-1}\big\}
= \max\big\{\lambda_{\min}^{-1},\, \lambda_{\max}\big\}
= \exp\Big(\max_i \big|\log\lambda_i\big|\Big)
= \exp\big(\|v\|_\infty\big),
\end{equation}
so $\log\tilde\kappa = \|v\|_\infty = \dT(\Th_X,\Th_Y)$, which is an identity.
\hfill$\square$

\subsection{Proof of Proposition~\ref{prop:node}}

By Assumption~\ref{as:all}(ii), $\dR_\ell(p,q)^2 = q_\ell(\epq)$. Hence for any
pair $p\neq q$,
\begin{equation}
\frac{\dR_\ell(p,q)^2}{\dR_{\ell-1}(p,q)^2} = \frac{q_\ell(\epq)}{q_{\ell-1}(\epq)}
\;\in\; [\mu_{\min},\mu_{\max}] = [\lambda_{\max}^{-1},\lambda_{\min}^{-1}],
\end{equation}
because $\epq$ is one particular vector and the Rayleigh quotient over all
vectors has that range. The step from $\one^\perp$ to $\R^N$ is lossless by
Lemma~\ref{lem:inert}; the step from $\{\epq\}$ to $\one^\perp$ is a relaxation
and is in general strict, which is the source of the slack in this proposition. Squaring
\eqref{eq:kappa},
\begin{equation}
\kappa_\ell^2
= \max_{p\neq q}\max\left\{\frac{q_\ell(\epq)}{q_{\ell-1}(\epq)},\,
                           \frac{q_{\ell-1}(\epq)}{q_\ell(\epq)}\right\}
\;\le\; \max\big\{\lambda_{\min}^{-1},\lambda_{\max}\big\}
\;=\; \exp\big(\dT\big),
\end{equation}
and taking logarithms gives $2\log\kappa_\ell \le \dT$. If
$\Th^{(\ell)}x=\lambda\Th^{(\ell-1)}x$, then $u=\Th^{(\ell-1)}x$ gives
$q_\ell(u)/q_{\ell-1}(u)=\lambda^{-1}$, so the set on which the ratio, or its
reciprocal, attains $e^{\dT}$ is $\Th^{(\ell-1)}E_{\lambda^\star}$ for an extreme
$\lambda^\star$ with $|\log\lambda^\star|=\dT$. The maximum over difference
vectors equals $e^{\dT}$, and hence $2\log\kappa_\ell = \dT$, if and only if some
$\epq$ lies in that set. \hfill$\square$

\subsection{Proof of Proposition~\ref{prop:equiv}}

This follows from the elementary norm inequalities
$\|v\|_\infty \le \|v\|_2 \le \sqrt{N}\|v\|_\infty$ for $v\in\R^N$. The left
inequality is attained when exactly one $\lambda_i \ne 1$ and the right when all
$|\log\lambda_i|$ are equal. Under the construction of Section~\ref{sec:method}
the second case cannot occur, since Lemma~\ref{lem:inert} forces $\lambda = 1$
along $\one$, so at most $N-1$ entries of $v$ are nonzero and
$\|v\|_2\le\sqrt{N-1}\,\|v\|_\infty$. This constant is attained within the
class. Given $\Th_X = \Lap_X + \sigma^{-2}I$ and $c>1$, set
$\Lap_Y = c\,\Lap_X + (c-1)\sigma^{-2}\Lap_{K_N}/N$, where
$\Lap_{K_N} = NI - \one\one^\top$ is the Laplacian of the complete graph, so
$\Lap_Y$ is a valid Laplacian. Since $\Lap_{K_N}/N$ acts as the identity on
$\one^\perp$, $\Th_Y = \Lap_Y + \sigma^{-2}I$ equals $c\,\Th_X$ on $\one^\perp$,
so every generalized eigenvalue on $\one^\perp$ equals $c$ and
$\Gscore = \sqrt{N-1}\log c = \sqrt{N-1}\,\dT$. Chaining with
Proposition~\ref{prop:node} gives $2\log\kappa_\ell \le \dT \le \Gscore_\ell$.
\hfill$\square$

\subsection{Proof of Proposition~\ref{prop:damage}}

By Assumption~\ref{as:all}(ii), $\dR_\ell(p,q)^2 = \epq^\top(\Th^{(\ell)})^{-1}\epq$
and $\tilde\dR_\ell(p,q)^2 = \epq^\top(\tilde\Th^{(\ell)})^{-1}\epq$. Applying
Proposition~\ref{prop:thompson} to the pair $(\Th^{(\ell)},\tilde\Th^{(\ell)})$,
the ratio of the two quadratic forms lies in $[e^{-\dT},e^{\dT}]$ with
$\dT = \dT(\Th^{(\ell)},\tilde\Th^{(\ell)})$ for every $u \in \R^N$, and in
particular for $u = \epq$. Taking logarithms and halving, since the metrics are
square roots of those forms, gives
$|\log(\tilde\dR_\ell/\dR_\ell)| \le \tfrac12\dT$. The second inequality is
Proposition~\ref{prop:equiv}. \hfill$\square$

\section{Edge Importance and Spectral Sparsification}
\label{app:edge}

Here we derive the pruning score $\rho_{pq}$ of \eqref{eq:rho}. Write the
Laplacian in edge form, $\Lap = \sum_{(p,q)\in E} w_{pq}\,\epq\epq^{\top}$, and
split the objective \eqref{eq:gsp} as $F(\Th) = F_1(\Th) - \tfrac1D F_2(\Th)$ with
$F_1 = \log\det\Th$ and $F_2 = \Tr(X^\top\Th X)$.

\paragraph{Edge weights.} We adopt the inverse-square-distance weighting
$w_{pq} \coloneqq \|x_p - x_q\|_2^{-2} = d_{\mathrm{dat}}(p,q)^{-1}$ as a
modeling choice. We state it here rather than derive it, since the derivation
below treats $w_{pq}$ as a free variable.

\paragraph{Derivative of the log-determinant.} Using
$\partial \log\det\Th/\partial\Th = \Th^{-1}$ and
$\partial\Th/\partial w_{pq} = \epq\epq^{\top}$,
\begin{equation}
\frac{\partial F_1}{\partial w_{pq}}
= \Tr\!\left(\Th^{-1}\epq\epq^{\top}\right)
= \epq^{\top}\Th^{-1}\epq
= \Reff(p,q).
\end{equation}
This is an identity rather than an approximation, and it is exactly the
regularized effective resistance produced by the estimator of \eqref{eq:gsp}.
Replacing $\Reff$ by the unregularized $\epq^\top\Lap^\dagger\epq$ would introduce
an approximation and would additionally require the graph to be connected.

\paragraph{Derivative of the trace term.}
\begin{equation}
F_2(\Th) = \frac{\Tr(X^{\top}X)}{\sigma^{2}}
+ \sum_{(p,q)\in E} w_{pq}\,\|X^{\top}\epq\|_2^{2},
\qquad
\frac{\partial F_2}{\partial w_{pq}} = \|X^{\top}\epq\|_2^{2} = d_{\mathrm{dat}}(p,q),
\end{equation}
using $\|X^\top\epq\|_2^2 = \|x_p - x_q\|_2^2$.

\paragraph{Stationarity and the edge score.} Setting
$\partial F/\partial w_{pq} = 0$ gives
$\Reff(p,q) = d_{\mathrm{dat}}(p,q)/D$, so at a stationary point $D\,\Reff(p,q)/d_{\mathrm{dat}}(p,q) = 1$, and departure
from stationarity is measured by the dimensionless ratio, whose stationary value
is $1/D$,
\begin{equation}
\rho_{pq} \;=\; \frac{\Reff(p,q)}{d_{\mathrm{dat}}(p,q)} \;=\; w_{pq}\,\Reff(p,q),
\end{equation}
where the last equality uses the weighting choice above. A $\rho_{pq}$ above
$1/D$ marks an edge whose contribution to $\log\det\Th$ outweighs its trace
penalty and which should be retained, while a $\rho_{pq}$ below $1/D$ marks an
edge whose weight can be reduced while locally increasing $F$. Since $D$ is
common to all edges, the ranking by $\rho_{pq}$ is unaffected. The quantity $w_{pq}\Reff(p,q)$ is the regularized analogue of the leverage score
$w_{pq}R_{\mathrm{eff}}(p,q)$ that \citet{spielman2011graph} sample by. We prune
deterministically and without reweighting, so this procedure inherits the
motivation of spectral sparsification but not its approximation guarantee, which
requires random sampling with reweighting. We
approximate the resistances using low-resistance-diameter decomposition
\citep{cheng2024sagman, aghdaei2022hyperef}.

\section{Baseline Criteria for Pruning}
\label{app:baselines}

\paragraph{Cosine similarity.} Treating a decoder layer as a residual update
$\mathbf{p}^{(\ell+1)} = \mathbf{p}^{(\ell)} + f(\mathbf{p}^{(\ell)};\theta^{(\ell)})$,
a layer whose output closely matches its input contributes little and may be
considered redundant. Redundancy is therefore scored by the mean token-level
cosine similarity between $\mathbf{p}^{(\ell)}$ and $\mathbf{p}^{(\ell+n)}$ over
randomly sampled sequences, and the interval maximizing it is selected for
pruning. Block Influence \citep{men2024shortgpt} equals $1-\cos$ and is an affine
reparameterization of this criterion. Cosine similarity captures only angular
relationships, and being symmetric and scale-invariant it cannot distinguish a
layer that expands distances from one that contracts them.

\paragraph{KL divergence.} We assess functional redundancy by adding Gaussian
noise $\epsilon\sim\mathcal{N}(0,\sigma_{\mathrm{KL}}^2 I)$ with
$\sigma_{\mathrm{KL}} = 10^{-2}$ to the hidden states at layer $\ell$,
propagating the perturbed states through the remaining layers, normalizing both
clean and perturbed states at layer $\ell+n$ into token-wise distributions with a
softmax, and averaging the KL divergence over tokens and samples
\citep{hershey2007approximating}. A lower value indicates greater invariance of
the downstream layer to perturbations introduced at layer $\ell$, suggesting
redundancy.

\clearpage
\section{Additional Figures}
\label{app:permodel}

\begin{figure}[!htbp]
  \centering
  \includegraphics[width=0.72\linewidth]{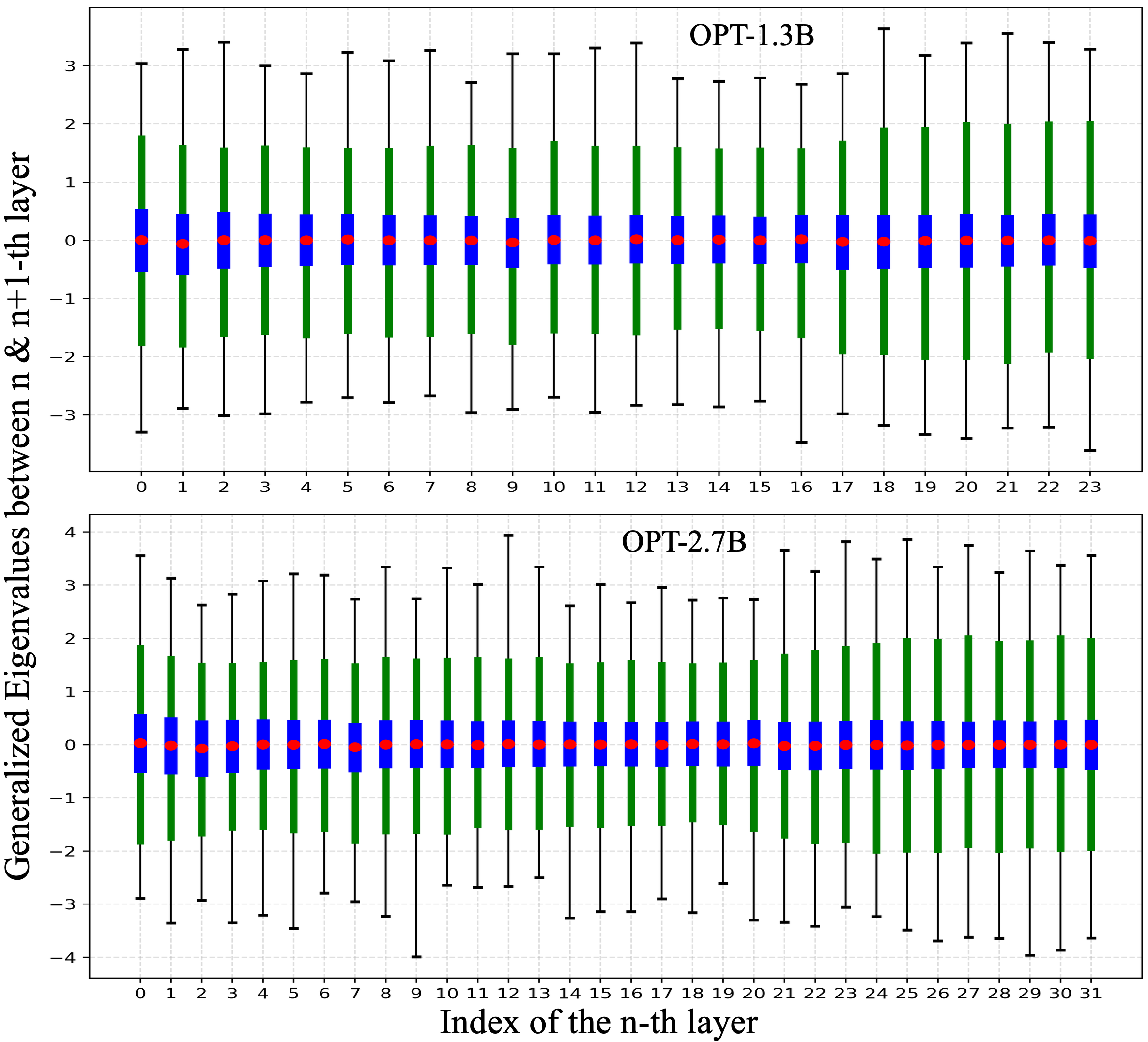}
  \caption{Generalized eigenvalues of input versus output representations across
  OPT-1.3B and OPT-2.7B layers. The vertical axis, labelled ``Generalized
  Eigenvalues'', shows their logarithms $\log\lambda_i$, and layers are indexed
  from 0. Black: extreme 2 percentiles; green: outer
  quartiles (1st and 4th); blue: interquartile range (2nd and 3rd); red dot:
  median. The bulk of each spectrum sits near $\log\lambda = 0$ while the extremes
  do not, which is the empirical content of Remark~\ref{rem:why}. The green
  envelopes of the two models are nearly identical, which suggests that
  comparable LLMs apply similar geometric transformations to their mean-pooled
  sequence embeddings from layer to layer.}
  \label{fig:spectra}
\end{figure}

\begin{figure}[!htbp]
    \centering
    \includegraphics[width=\linewidth]{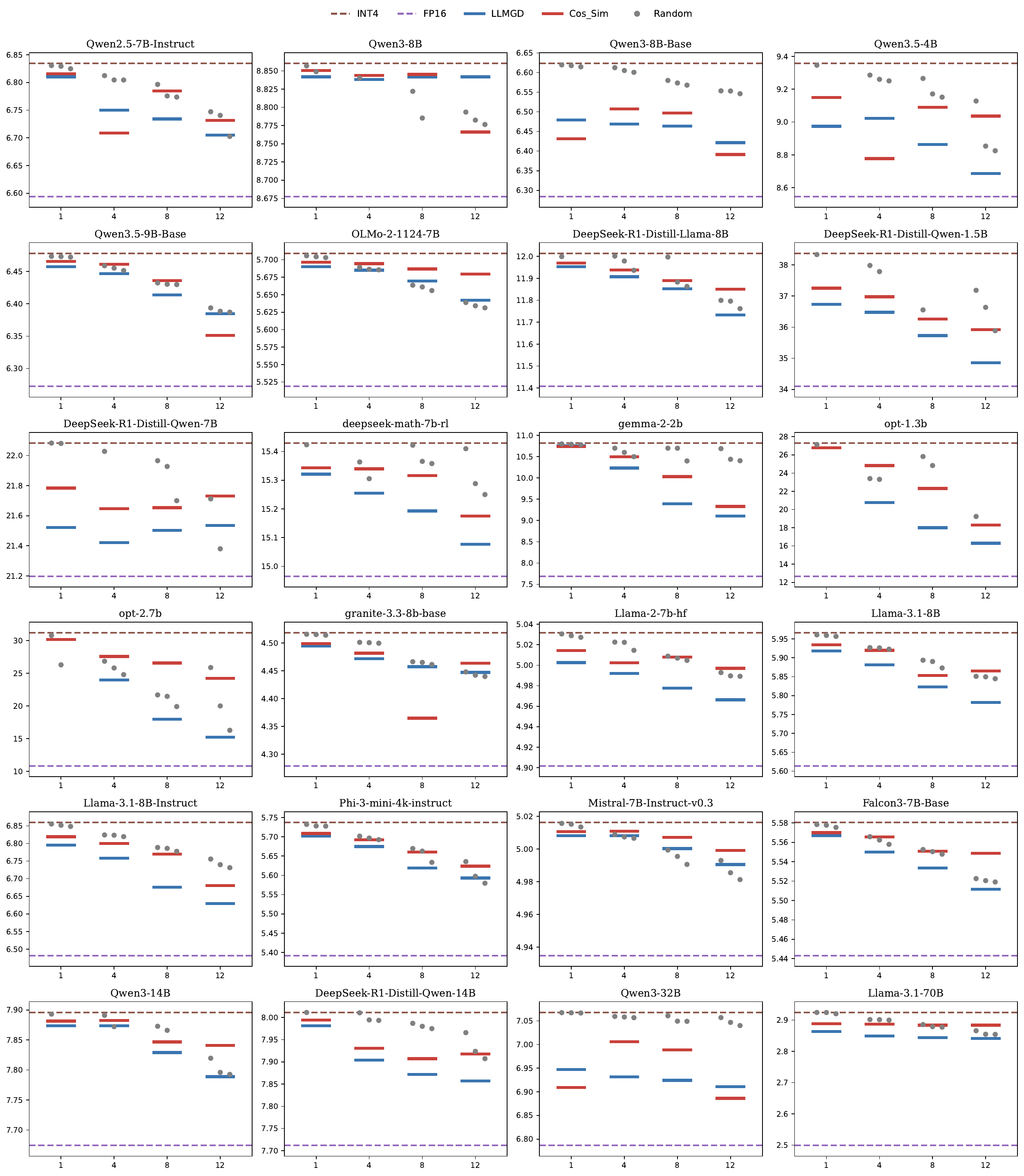}
    \caption{WikiText-2 perplexity under mixed-precision INT4 across 24 models,
    with the top $k \in \{1,4,8,12\}$ layers preserved in FP16 as selected by
    \LLMGD{}, by cosine similarity, and at random. Dashed lines mark the uniform
    INT4 and full FP16 references; random selection is shown as individual draws.
    Lower is better. This model set overlaps with but is not identical to that of
    Table~\ref{tab:restore}; it also includes Llama-3.1-70B, which is not in that
    table.}
    \label{fig:ppl}
\end{figure}

\FloatBarrier
\section{Prefill Latency}
\label{app:latency}

Latency was measured as the time to run one 2048-token window through the model
at batch size one, which is the forward pass used for perplexity evaluation, and
is reported relative to the FP16 model on the same hardware. Measurements were
taken on Tesla V100S GPUs, which have no fast low-bit matrix kernels, on a
machine shared with other jobs. We therefore report medians over models and do
not interpret individual model values; this is also why we draw no conclusion
from the small differences between the two selection criteria.

\begin{table}[h]
  \caption{Prefill latency relative to FP16, median over the models evaluated on
  a single GPU. Lower is faster. The last two rows use \LLMGD{} to choose which
  layers remain in FP16, from an earlier ranking run (see text); cosine selection
  is within $0.02\times$ of both and is not distinguishable from them at this
  precision.}
  \label{tab:latency}
  \centering
  \begin{small}
  \begin{tabular}{lcc}
    \toprule
    Configuration & Prefill vs.\ FP16 & Range \\
    \midrule
    FP16                                      & 1.00$\times$ & \textendash{} \\
    GPTQ 4-bit                                & 1.02$\times$ & 0.96\textendash1.06 \\
    GPTQ 3-bit                                & 1.07$\times$ & 1.01\textendash1.14 \\
    HQQ 4-bit                                 & 1.18$\times$ & 1.14\textendash1.29 \\
    Uniform HQQ 3-bit                         & 1.28$\times$ & 1.22\textendash1.46 \\
    \midrule
    HQQ 3-bit, \LLMGD{} FP16 layers, $\leq 1.10\times$ PPL & 1.12$\times$ & \textendash{} \\
    HQQ 3-bit, \LLMGD{} FP16 layers, $\leq 1.05\times$ PPL & 1.08$\times$ & \textendash{} \\
    \bottomrule
  \end{tabular}
  \end{small}
\end{table}

Three observations follow. First, no configuration is faster than FP16 on this
hardware. The V100 generation has no fast 3-bit or 4-bit kernels, and the HQQ
backend reconstructs FP16 weights on every forward pass, so low-bit storage buys
memory rather than speed here. Second, and more usefully, a mixed-precision model
is \emph{faster} than the uniform 3-bit model it replaces, $1.08\times$ against
$1.28\times$ at the $1.05\times$ perplexity target, because every layer retained
in FP16 also avoids that dequantization. Within the HQQ 3-bit family the
relationship is close to linear in the fraction $f$ of layers kept in FP16,
\begin{equation}
\text{latency} \;\approx\; 1.27 - 0.28\,f ,
\end{equation}
with a maximum residual of $0.023$ across the five configurations measured, so a
selection criterion affects latency only through how many layers it retains and
not through which ones. The mixed-precision rows of Table~\ref{tab:latency} were
measured on selections from an earlier ranking run, in which $45\%$ and $66\%$ of
layers remained in FP16 at the two targets, rather than the $42.2\%$ and $65.2\%$
of Table~\ref{tab:memory}. By the fit above, the Table~\ref{tab:memory}
selections correspond to about $1.15\times$ and $1.09\times$, still well below
uniform 3-bit.

Third, the penalty is a property of the quantization backend rather than of
mixed precision. GPTQ 4-bit runs at $1.02\times$ FP16, and for an int4 backend
the latency is flat in the number of FP16 layers, varying by $0.01\times$ between
one and twelve retained layers. On a format with fast low-bit kernels the memory
saving reported in Table~\ref{tab:memory} could therefore come at close to FP16
speed. We have not measured that combination, and decode latency was not measured
at all.

\section{Hyperparameters and Experimental Details}
\label{app:hyper}

\begin{table}[h]
  \caption{Wall-clock time in seconds for one \LLMGD{} evaluation between two
  layers, mean $\pm$ standard deviation over repeated runs, with $k=20$, one
  low-resistance-diameter decomposition level, a weighted graph, and the
  generalized eigendecomposition on a Tesla V100S GPU. \emph{Manifold formation} is the sum of
  $k$-NN graph construction, sparsification and conversion to the SPD matrix
  $\Th=\Lap+\sigma^{-2}I$; \emph{geodesic} is the solution of the matrix pencil
  and the evaluation of \eqref{eq:llmgd}; the last column is their sum. Timings
  start from extracted hidden states.}
  \label{tab:runtime}
  \centering
  \begin{footnotesize}
  \setlength{\tabcolsep}{4pt}
  \begin{tabular}{rcccccc}
    \toprule
    & \multicolumn{4}{c}{Manifold formation} & & \\
    \cmidrule(lr){2-5}
    $N$ & $k$-NN graph & Sparsification & SPD conversion & Total & Geodesic & \LLMGD{} \\
    \midrule
    1{,}000  & $0.041 \pm 0.003$ & $0.134 \pm 0.036$ & $0.001 \pm 0.000$ & $0.177 \pm 0.037$ & $0.019 \pm 0.001$  & $0.195 \pm 0.037$ \\
    2{,}000  & $0.079 \pm 0.003$ & $0.186 \pm 0.014$ & $0.006 \pm 0.000$ & $0.270 \pm 0.015$ & $0.065 \pm 0.003$  & $0.336 \pm 0.015$ \\
    5{,}000  & $0.221 \pm 0.014$ & $0.581 \pm 0.036$ & $0.057 \pm 0.010$ & $0.859 \pm 0.040$ & $0.593 \pm 0.012$  & $1.451 \pm 0.041$ \\
    10{,}000 & $0.542 \pm 0.007$ & $1.150 \pm 0.078$ & $0.276 \pm 0.012$ & $1.968 \pm 0.090$ & $3.605 \pm 0.149$  & $5.572 \pm 0.174$ \\
    15{,}000 & $1.009 \pm 0.016$ & $1.983 \pm 0.085$ & $0.701 \pm 0.020$ & $3.693 \pm 0.095$ & $11.071 \pm 0.484$ & $14.764 \pm 0.494$ \\
    20{,}000 & $1.584 \pm 0.025$ & $3.122 \pm 0.223$ & $1.402 \pm 0.250$ & $6.107 \pm 0.417$ & $25.952 \pm 0.616$ & $32.060 \pm 0.744$ \\
    \bottomrule
  \end{tabular}
  \end{footnotesize}
\end{table}

Three things are worth noting in Table~\ref{tab:runtime}. First, the absolute
cost is modest. A layer pair at $N=20{,}000$, the size used for the quantization
scores, takes $32$ seconds, so scoring every layer of a model, even computing each
pair independently, takes about 13 minutes for the 24-layer OPT-1.3B and about 34
for the 64-layer Qwen3-32B on a single device. These timings exclude the forward
passes that extract the hidden states, which every criterion we compare
requires.

Second, the cost structure changes with $N$, in the way the complexity
analysis predicts. Building the $k$-NN graph takes approximately
$\mathcal{O}(N\log N)$ with approximate nearest neighbors
\citep{malkov2018efficient} and sparsification $\mathcal{O}(Ndm)$ for average
degree $d$ and Krylov order $m$ \citep{cheng2024sagman}, while the generalized
eigendecomposition is $\mathcal{O}(N^3)$. Manifold formation grows slowly: doubling $N$ from
$10{,}000$ to $20{,}000$ multiplies it by $3.1$. The generalized
eigendecomposition, the only cubic step, grows by a factor of $7.2$ over the same
range, close to the factor of $8$ that $\mathcal{O}(N^3)$ predicts. It accounts
for $10\%$ of the time at $N=1{,}000$, $41\%$ at $5{,}000$, $65\%$ at $10{,}000$ and
$81\%$ at $20{,}000$, so it is the dominant cost from about $N=10{,}000$ onward.

Third, even where it dominates, it remains affordable on GPU: at $N=20{,}000$,
the size we use, a layer pair still takes $32$ seconds.

\begin{table}[h]
  \caption{Pipeline hyperparameters for the \LLMGD{} estimator.}
  \label{tab:hyper}
  \centering
  \begin{small}
  \begin{tabular}{lll}
    \toprule
    Symbol & Meaning & Value \\
    \midrule
    $k$        & nearest neighbors in the initial graph        & 20 \\
    $\ell_{\mathrm{LRD}}$ & low-resistance-diameter decomposition levels & 1 \\
    weighting  & edge weights $w_{pq}$                          & $\|x_p-x_q\|_2^{-2}$ \\
    $N$        & calibration samples per layer                  & 20{,}000 (10{,}000 for pruning) \\
    $\sigma^{-2}$ & ridge in $\Th=\Lap+\sigma^{-2}I$                & $10^{-4}$ ($\sigma^2=10^{4}$) \\
    $D$        & hidden width                                   & model-dependent \\
    pooling    & token aggregation                              & mean over sequence \\
    corpus     & calibration corpus                             & SlimPajama-6B \\
    \bottomrule
  \end{tabular}
  \end{small}
\end{table}

\paragraph{Calibration data.} Layer scores for quantization are computed from
20{,}000 sequences, and pruning intervals from 10{,}000, sampled from SlimPajama-6B
\citep{soboleva2023slimpajama}, drawn with RedPajama domain proportions
\citep{weber2024redpajama} following the data pipeline of LLM-Streamline
\citep{streamline_paper}. Replacement modules for the pruning experiments are
trained on a disjoint sample of 50{,}000 sequences drawn the same way, a
domain-distribution sampling strategy in the spirit of \citet{xia2024sheared}.
The calibration size of $20{,}000$ is a requirement of the method rather than a
tuning advantage: \LLMGD{} scores a layer by how it distorts the geometry of the
whole sample cloud, and the sample-level graph needs enough samples to resolve
the global connectivity between them (Section~\ref{sec:quant}). The baselines
score layers from per-layer statistics, gradients or quantization error and do
not build such a graph.
Hidden states are the per-layer outputs returned by the model, with index $0$ the
embedding output, so $\Gscore_1$ measures the first transformer layer. The
figures index layers from $0$, so layer $\ell$ in Figures~\ref{fig:spectra}
and~\ref{fig:reason} corresponds to $\Gscore_{\ell+1}$ in the text. In
standard implementations the last returned hidden state follows the final
normalization layer, so $\Gscore_L$ also reflects that normalization. Neighbor
search uses HNSW \citep{malkov2018efficient} on multiple threads, which is not
deterministic: with the same seed, repeated runs return slightly different
neighbor sets, which can swap the order of layers with low scores.

\paragraph{Evaluation.} Perplexity is measured on WikiText-2. Reasoning benchmarks are GSM8K, MATH500
and AIME 2024, evaluated with chain-of-thought prompting using each model's chat
template.

\paragraph{Quantization.} We use HQQ \citep{badri2023hqq} at 3-bit precision with group size 64 for the
progressive restore and memory experiments, and INT4 for the fixed-budget and
reasoning experiments, using the NF4 format of \citet{dettmers2023qlora} as
implemented in bitsandbytes. All criteria are evaluated against the same quantized
checkpoints, so differences in the reported layer counts are attributable to the
ranking alone. Weight memory is the analytic size of the packed weights, the
per-group scales and zero points, the retained FP16 layers and the embeddings,
which is the quantity usually reported for post-training quantization. All
latency, perplexity and runtime measurements, including Table~\ref{tab:runtime},
were made on Tesla V100S GPUs on a shared machine.

\paragraph{Baseline implementations.} KurtBoost and SensiBoost follow
\citet{huang2025sensiboost}: KurtBoost is the Pearson kurtosis of a layer's
weights, and SensiBoost is the mean squared difference between the layer's outputs
under its original and its quantized weights on calibration inputs, which makes
it quantization-dependent. Fisher uses an empirical diagonal Fisher
proxy accumulated from parameter gradients. HAWQ-V2 uses a Hutchinson estimator of the Hessian trace, and HAWQ $\Omega$
weights that trace by the weight quantization perturbation
\citep{dong2020hawqv2}. AutoQuantize
follows the gradient-based format scoring of \citet{nvidia2024modelopt}. DeltaLoss
follows the first-order score of \citet{cheng2025signroundv2}, the sum of
$\|g_{a}\odot(A_q-A_f)\|_1$ and $\|g_{w}\odot(W_q-W_f)\|_1$ averaged over
calibration samples, adapted to transformer-block granularity; it therefore needs
both a quantized model and gradients through it.
Weight quantization error is $\|W - Q(W)\|_2$ summed over a layer's weight
matrices. Every criterion produces a layer ranking that is consumed by the same
restore procedure.

\section{Symbol Table}
\label{app:symbols}

\begin{table}[h]
  \centering
  \begin{small}
  \begin{tabular}{ll}
    \toprule
    $N$, $D$, $L$ & calibration samples; hidden width; number of layers \\
    $X^{(\ell)}\in\R^{N\times D}$ & pooled hidden states at layer $\ell$, rows are samples \\
    $\Lap^{(\ell)}$ & Laplacian of the sample graph at layer $\ell$ ($N\times N$) \\
    $\Th^{(\ell)} = \Lap^{(\ell)} + \sigma^{-2}I$ & SPD precision matrix at layer $\ell$ \\
    $\lambda_i$, $v$ & generalized eigenvalues of the pencil; $v_i = \log\lambda_i$ \\
    $\Gscore_\ell$, $\Gscore_{[a:b]}$ & layerwise and blockwise \LLMGD{}; $\Gscore = \|v\|_2$ \\
    $\dT$ & Thompson metric, $\|v\|_\infty$ \\
    $\kappa_\ell$, $\tilde\kappa$ & node-restricted and unrestricted bi-Lipschitz constants \\
    $\dR_\ell(p,q)$, $\Reff(p,q)$ & regularized resistance metric and its square \\
    \bottomrule
  \end{tabular}
  \end{small}
\end{table}

\end{document}